\documentclass[10pt,twocolumn,letterpaper]{article}

\usepackage[pagenumbers]{cvpr} 

\usepackage{array}
\usepackage{multirow}
\usepackage{colortbl}

\definecolor{cvprblue}{rgb}{0.21,0.49,0.74}
\usepackage[pagebackref,breaklinks,colorlinks,allcolors=cvprblue]{hyperref}

\usepackage[normalem]{ulem}
\usepackage{xcolor}

\def\confName{CVPR}
\def\confYear{2027}

\title{JeVLM: System 1.5 Made Easy for VLMs}

\author{
Shihua Zhang,\quad Haiquan Lu,\quad Xinchao Wang\thanks{Corresponding author}\\
National University of Singapore, Singapore\\
{\tt\small suhzhang001@gmail.com, haiquanlu@u.nus.edu, xinchao@nus.edu.sg}
}

\begin{document}
\maketitle
\begin{abstract}
    Recent System 1 models offer fast, intuitive judgments without extended deliberation, while System 2 models rely on autoregressive reasoning in vision-language models (VLMs) to tackle complex problems.
    Rather than treating these two systems separately, we explore whether a single VLM can leverage its own rapid decisions to steer the reasoning process, combining strong performance and high efficiency within a System 1.5 framework.
    In this paper, we introduce~\textbf{JeVLM}, a simple yet effective paradigm that turns a single frozen VLM into a System 1.5 reasoner by interleaving~\texttt{Pilot} mode for fast System 1-style decisions with~\texttt{Jet} mode for deliberate System 2-style reasoning and answering, without any additional training or auxiliary models.
    Specifically,~\texttt{Pilot} controls~\textbf{when~to~think}, adaptively initiating or terminating chain-of-thought (CoT) to avoid redundant and potentially misleading thinking. It also determines~\textbf{what~to~see}, limiting the visual evidence initially delivered to~\texttt{Jet} and supplying additional observations as needed. Guided by these decisions from~\texttt{Pilot},~\texttt{Jet} reasons or directly answers using the available CoT trace and selected visual evidence. In turn,~\texttt{Jet}'s evolving CoT trace informs~\texttt{Pilot}'s subsequent decisions, forming a closed-loop~\textbf{System 1.5} process to continuously adapt its own reasoning and visual evidence.
    Experiments across multiple VLM backbones and visual benchmarks demonstrate that~\textbf{JeVLM} rivals both System 2 CoT and recent System 1.5 methods, while offering substantial speedups on these VLM backbones.
    The project page is available at~\url{https://suhzhang.github.io/JeVLM}.
\end{abstract}
    
\section{Introduction}
\label{sec:intro}

\begin{figure}[t]
    \centering
    \includegraphics[width=\linewidth]{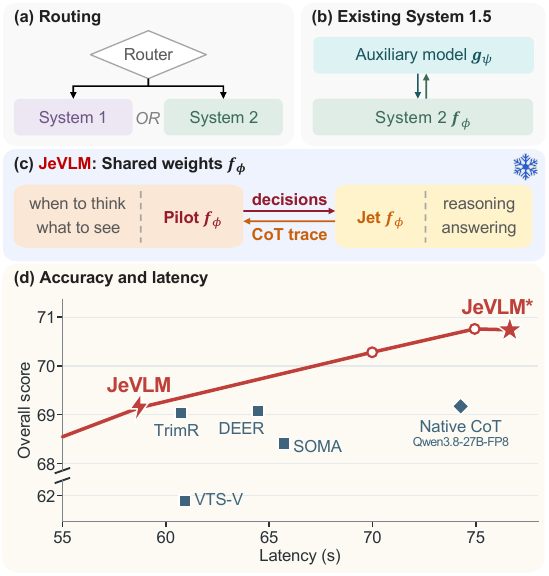}
    \vspace{-0.20in}
    \caption{
        Paradigms of different methods.
        (a) Routing selects between System 1 and System 2.
        (b) Auxiliary model guides System 2 reasoning.
        (c) Paradigm of~\textbf{JeVLM}.~\texttt{Pilot} steers~\texttt{Jet}, whose CoT informs subsequent decisions. Both share one frozen VLM.
        (d) Mean accuracy and latency across 10 benchmarks with Qwen3.8-27B-FP8~\cite{qwen38}.~\textbf{JeVLM} establishes a new Pareto frontier.
    }
    \label{fig:intro}
    \vspace{-0.15in}
\end{figure}

Benefiting from autoregressive chain-of-thought (CoT) reasoning of vision-language models (VLMs)~\cite{wei2022chain,liu2023visual}, modern intelligence systems are able to solve increasingly complex visual tasks, including visual question answering~\cite{shao2024visual,zhang2024multimodal}, visual reasoning~\cite{xu2025llava,huang2026vision}, visual grounding~\cite{man2025argus,bai2025univg}, video understanding~\cite{feng2026video,wang2026videorft},~\etc~\cite{shou2026halo,zhang2026make,chen2026seek}.
Despite its impressive effectiveness, some studies regard such an exquisite yet heavy system as System 2, while proposing a significantly lighter System 1 that can make fast and intuitive judgments with fewer output tokens or even only one token~\cite{zhang2026system,almeida2026jev,yu2026visual}.
A representative example is Jev~\cite{almeida2026jev}, which can directly answer structured questions within a single forward pass, offering comparable performance to System 2 models in various easy tasks,~\eg, multiple-choice question answering and text classification~\cite{deusser2026evaluating,li2026specialized,li2026so}.

To combine the complementary nature of System 1's efficiency and System 2's effectiveness as mentioned above, a straightforward way is routing to select between fast and slow reasoning, either once or repeatedly throughout task execution~\cite{fang2026thinkless,zhang2025adaptthink,yang2026think}, as shown in Figure~\ref{fig:intro}(a).
While promising, these methods primarily treat the two systems as alternatives, leaving their potential for deeper collaboration insufficiently explored.
This motivates recent studies on System 1.5, which explore closer integration of fast prediction and deliberate reasoning~\cite{wang2026system,gan2026sansi}.
Figure~\ref{fig:intro}(b) illustrates representative implementations that use auxiliary models to monitor and control ongoing reasoning~\cite{qian2026soma,lin2026trimr,bai2026multi}. Related approaches also learn control tokens that interleave textual reasoning and visual grounding~\cite{hu2026tvi}.
However, these approaches rely on model-specific engineering or dedicated training for these control mechanisms, making it challenging to readily equip off-the-shelf VLMs with System 1.5 capabilities.
This raises a practical question:~\textit{Can System 1.5 be made easy for VLMs by using their own fast decision abilities to steer their reasoning process?}

In this paper, we introduce~\textbf{JeVLM}, a simple yet effective paradigm that enables an existing VLM itself to operate as a System 1.5 reasoner without additional training.
As shown in Figure~\ref{fig:intro}(c),~\textbf{JeVLM} consists of two interleaved modes within the same frozen VLM $\boldsymbol{f}_\phi$.
Specifically,~\texttt{Pilot} makes fast decisions about when to think and what to see without autoregressive token generation.
These decisions then determine whether~\texttt{Jet} should conduct CoT reasoning or proceed to answering, as well as what visual evidence it should receive.
After each reasoning segment,~\texttt{Pilot} updates the decisions based on all accumulated CoT context, guiding~\texttt{Jet}'s subsequent reasoning as the task unfolds.
This iterative collaboration allows~\textbf{JeVLM} to adapt reasoning effort and visual evidence to the needs of each task, helping the model focus on useful observations and avoid unnecessary reasoning.
In this way,~\textbf{JeVLM} easily enables a single frozen VLM to operate as a System 1.5 reasoner without additional training or auxiliary models, while achieving better reasoning performance and lower inference latency, as shown in Figure~\ref{fig:intro}(d).

In summary, our main contributions are as follows:
\begin{itemize}
    \item Our proposed~\textbf{JeVLM} shows that a single frozen VLM can implement System 1.5 through the interaction of its fast decisions and deliberate reasoning, without additional training or auxiliary models.
    \item We develop an iterative collaboration between~\texttt{Pilot} and~\texttt{Jet} to build the System 1.5, where System-1-style fast decisions jointly control CoT progression and visual evidence selection based on the evolving reasoning trace.
    \item Experiments across 3 VLM backbones and 10 benchmarks show that, compared with native CoT and existing methods,~\textbf{JeVLM} achieves better accuracy, while reducing the inference latency.
\end{itemize}

\section{Related Work}
\label{sec:related_work}

\subsection{System 1 models}
\label{subsec:sys1}

The view that System 1 is fast and intuitive while System 2 is slow and analytical originates from human cognition theories~\cite{stanovich200024,kahneman2003perspective}.
In modern VLMs, they generally correspond to direct answering and explicit reasoning with autoregressive CoT~\cite{zhang2026system}, respectively.
Recent studies further explore non-generative System 1 models such as Jev~\cite{almeida2026jev} that directly evaluate predefined answer options within a single forward pass, enabling fast and structured decision-making without autoregressive decoding.
Related studies extend such decision models to multimodal inputs~\cite{yu2026visual,zhu2026videojev,qin2026mjev}, develop specialized decision architectures~\cite{zhuang2026startlux,li2026jeva}, examine decision capabilities in pretrained language models~\cite{zhang2026anyjev,li2026llm2jev}, and even generate images~\cite{liu2026jeveration}.

\subsection{Routing between System 1 and System 2}
\label{subsec:routing}

System 1 is efficient but may struggle with complex tasks, whereas System 2 offers stronger reasoning capabilities at a higher computational cost.
Therefore, researchers propose routing that selects between direct answering and CoT to balance efficiency and reasoning ability.
Some approaches learn this choice based on task difficulty~\cite{fang2026thinkless,zhang2025adaptthink,tu2026learning,wang2026think}, while others use the confidence of initial predictions to determine whether additional reasoning is needed~\cite{zhuang2026startlux,liu2026videoauto}.
More fine-grained approaches adapt reasoning depth across different steps of task execution~\cite{yang2026think}.
Although routing can occur once or repeatedly, these methods primarily treat fast and slow inference as mutually exclusive execution paths.
Our~\textbf{JeVLM} instead uses fast decisions to guide ongoing CoT and select visual evidence, with the evolving reasoning trace informing subsequent decisions.

\begin{figure*}[t]
    \centering
    \includegraphics[width=1.00\linewidth]{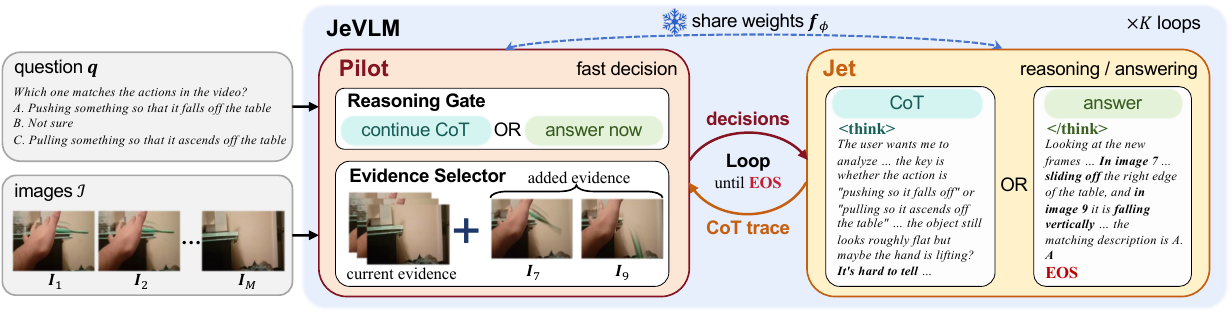}
    \vspace{-0.25in}
    \caption{
        Framework of~\textbf{JeVLM}, with~\texttt{Pilot} and~\texttt{Jet} sharing one frozen VLM.
        In each loop,~\texttt{Pilot} considers the question $\boldsymbol{q}$, all input images $\mathcal{I}$, and the available CoT trace.
        Its Reasoning Gate chooses between further CoT and answering, while its Evidence Selector selects images to supplement~\texttt{Jet}'s existing context.
        Guided by the decisions,~\texttt{Jet} either continues the CoT and returns the updated trace to~\texttt{Pilot} for the next loop, or produces the final answer ending with EOS.
    }
    \vspace{-0.05in}
    \label{fig_method}
\end{figure*}

\subsection{System 1.5 and adaptive reasoning}
\label{subsec:system1_5}

System 1.5 brings fast decisions and deliberate reasoning into closer collaboration.
For example, System-1.5 Reasoning learns dynamic shortcuts across model depth and latent reasoning steps~\cite{wang2026system}, while SanSi refines structured decisions through recurrent hidden-state computation without generating reasoning tokens~\cite{gan2026sansi}.
More closely related to our work, SOMA uses a separate System 1 model to monitor and intervene in explicit System 2 reasoning, with the updated trace informing subsequent judgments~\cite{qian2026soma}.
Such ongoing control also involves deciding how much computation to allocate and when to stop CoT~\cite{sun2026stop,yue2026mars}.
DEER uses confidence in a trial answer to decide when to stop~\cite{yang2026dynamic}, while Certaindex allocates computation using answer consistency~\cite{fu2024efficiently}.
TrimR reads Yes/No probabilities from a separate lightweight verifier to check consistency between intermediate answers and stop redundant reasoning without generating verification text~\cite{lin2026trimr}.
VTS-V similarly decides whether to continue visual reasoning, using a trained verifier to assess the evolving trajectory~\cite{bai2026multi}.
Additionally, visual reasoning in VLMs also involves deciding which evidence to use as CoT develops.
Some methods revisit visual inputs or add informative observations to the reasoning context~\cite{bi2026think,li2026aim,liu2026let}.
TVI-CoT learns Think, Look, and Answer control tokens to interleave textual reasoning, visual grounding, and answering~\cite{hu2026tvi}.
For videos, ReViSe selects additional frames based on accumulated summaries, while VideoSeek gathers evidence through adaptive tool use~\cite{xu2026towards,lin2026videoseek}.
DMLR incorporates visual evidence into latent reasoning through feature injection~\cite{liu2026reasoning}, while ECRD guides decoding with an expanding pool of textual visual evidence and invokes a visual decider when uncertainty remains~\cite{zhang2026see}.
AVIS combines visual token pruning with a learned difficulty predictor that determines the number of reasoning rollouts~\cite{jeddi2026avis}.
Different from these methods, our~\textbf{JeVLM} implements System 1.5 by coupling non-autoregressive decisions with autoregressive reasoning within a single frozen VLM, without additional training or auxiliary models. Using all input images and~\texttt{Jet}'s evolving CoT,~\texttt{Pilot} jointly decides whether to reason or answer and which images to add. These decisions then guide~\texttt{Jet}, whose updated CoT in turn informs subsequent~\texttt{Pilot} judgments.

\section{Method}
\label{sec:method}

In this section, we present~\textbf{JeVLM}, a System 1.5 framework that uses a single frozen VLM's fast judgments to guide its reasoning and visual evidence selection.
We first introduce the overall framework (Sec.~\ref{sec_overview}) and then describe how~\texttt{Pilot} decides when to think and what to see (Sec.~\ref{sec:pilot_mode}).
We next explain how~\texttt{Jet} executes these decisions and feeds its evolving CoT back to~\texttt{Pilot}, completing the inference loop (Sec.~\ref{sec_jet}).
Finally, we describe our efficient inference through context and parameter reuse (Sec.~\ref{sec_efficient_inference}) and provide implementation details (Sec.~\ref{sec_implementation}).

\subsection{Overview}
\label{sec_overview}

In standard VLM inference, a model $\boldsymbol{f}_\phi$ takes a question $\boldsymbol{q}$ and visual input $\mathcal{I}=\{\boldsymbol{I}_1,\ldots,\boldsymbol{I}_M\}$ and generates a response through autoregressive next-token prediction~\cite{liu2023visual,xu2025llava}.
Each $\boldsymbol{I}_i$ is an image or a sampled video frame, and $\boldsymbol{q}$ includes the task instructions and required answer format.
When CoT is enabled, the model keeps reasoning until producing the final answer, with the supplied images and accumulated CoT remaining in the context throughout inference~\cite{wei2022chain,shao2024visual,zhang2024multimodal}.
However, as the CoT develops, the need for further reasoning and the relevance of individual images may change~\cite{yang2026dynamic,xu2026towards}.
Therefore, our~\textbf{JeVLM} adds fast decisions on this inference process to control whether further reasoning is needed and which visual evidence to use.
As shown in Figure~\ref{fig_method}, the same frozen VLM operates in~\texttt{Pilot} mode for fast decisions and~\texttt{Jet} mode for reasoning and answering.
The two modes form a closed loop indexed by $k=1,\dots,K$, with each loop consisting of~\texttt{Pilot}'s decisions followed by~\texttt{Jet}'s execution.
In loop $k$, a Reasoning Gate decides whether further CoT is needed, while an Evidence Selector chooses images to add to~\texttt{Jet}'s context.
Both judgments use all input images and the available CoT history.
Then~\texttt{Jet} incorporates the selected images with its previous context, and follows the gate's decision to reason or answer.
When CoT reasoning is chosen and activated,~\texttt{Jet} pauses after every $\Delta$ newly generated tokens and returns the accumulated trace back to~\texttt{Pilot} for loop $k+1$.
Once final answer generation begins,~\texttt{Jet} proceeds without thinking until the End of Sequence (EOS).
This loop adjusts the amount of reasoning and the visual evidence supplied to~\texttt{Jet} as the task unfolds, reducing unnecessary computation and distractions from irrelevant or ambiguous images.

\subsection{Pilot mode for fast decisions}
\label{sec:pilot_mode}

\begin{figure}[t]
    \centering
    \includegraphics[width=\linewidth,pagebox=cropbox,clip]{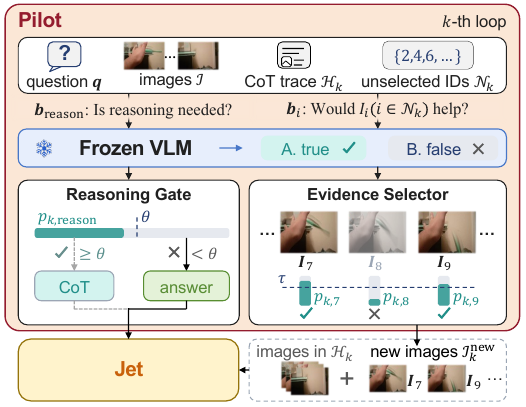}
    \caption{
        Fast decisions in~\texttt{Pilot} at loop $k$.
        The frozen VLM scores the reasoning and image selection statements using ``A'' (true) and ``B'' (false) logits.
        The Reasoning Gate and Evidence Selector apply thresholds $\theta$ and $\tau$, respectively.
        Here, the gate selects answering, so~\texttt{Jet} answers directly using its existing context $\mathcal{H}_k$ together with the newly selected images $\mathcal{I}_k^{\text{new}}=\{\boldsymbol{I}_7,\boldsymbol{I}_9\}$.
    }
    \vspace{-0.05in}
    \label{fig:pilot_mode_compact}
\end{figure}

As discussed in Sec.~\ref{sec_overview}, the need for further reasoning and visual evidence may change as CoT works toward an answer.
We therefore use~\texttt{Pilot} to assess whether further CoT is needed and which images would help.
Figure~\ref{fig:pilot_mode_compact} illustrates the details of~\texttt{Pilot}, which includes a Reasoning Gate to decide whether to continue reasoning and an Evidence Selector to choose which images to add to the existing evidence.
Note that these two components are not separate models. They are actually both implemented by the same frozen VLM model.
Specifically, at the start of loop $k$,~\texttt{Pilot} combines its current input state $\boldsymbol{s}_k^{\text{Pilot}}=(\boldsymbol{q},\mathcal{I},\mathcal{H}_k,\mathcal{N}_k)$ with two different types of statements $\boldsymbol{b}_{\text{reason}}$ and $\{\boldsymbol{b}_i\mid i\in\mathcal{N}_k\}$.
Here, $\mathcal{H}_k$ records the accumulated text context and selected images throughout the current CoT.
$\mathcal{N}_k=\{1,\ldots,M\}\setminus\operatorname{ID}(\mathcal{H}_k)$ is the set of unselected image IDs, where $\operatorname{ID}(\mathcal{H}_k)$ extracts the IDs of already selected images in $\mathcal{H}_k$.
And initially, $\mathcal{H}_1=\emptyset$ and $\mathcal{N}_1=\{1,\ldots,M\}$ at the first loop.
$\boldsymbol{b}_{\text{reason}}$ asserts that further reasoning is needed, while $\boldsymbol{b}_i$ declares that an unselected image $\boldsymbol{I}_i$ would help answer the question, provided for the Reasoning Gate and Evidence Selector, respectively.
The model judges whether each statement is true or false using the same state $\boldsymbol{s}_k^{\text{Pilot}}$, guiding the subsequent reasoning control and evidence selection.

However, the frozen VLM cannot output a binary decision directly.
Although it can generate a textual answer as ``Yes'' or ``No'', this often requires autoregressive decoding and defeats our purpose of using~\texttt{Pilot} for fast decisions.
To solve this, we obtain a decision score directly from the VLM's logits of the first response token, and stop the decoding process before any other tokens are generated.
For either type of statement, we construct a prompt $(\boldsymbol{s}_k^{\text{Pilot}},\boldsymbol{b})$ containing the current state, the statement, and two options labeled ``A'' for true and ``B'' for false.
With thinking disabled, the VLM $\boldsymbol{f}_{\phi}$ outputs logits $\boldsymbol{z}_{k,b}$ of the full pre-defined vocabulary:
\begin{equation}
    \boldsymbol{z}_{k,b}
    =\boldsymbol{f}_{\phi}\bigl(\boldsymbol{s}_k^{\text{Pilot}},\boldsymbol{b}\bigr).
    \label{eq:pilot_logits}
\end{equation}
We then normalize the logits of ``A'' and ``B'' to obtain the probability for statement $\boldsymbol{b}$ being true:
\begin{equation}
    P_k(\text{true}\mid \boldsymbol{s}_k^{\text{Pilot}},\boldsymbol{b})
    =
    \frac{\exp \boldsymbol{z}_{k,b}[\ell(\mathrm{A})]}
    {\exp \boldsymbol{z}_{k,b}[\ell(\mathrm{A})]
    +\exp \boldsymbol{z}_{k,b}[\ell(\mathrm{B})]},
    \label{eq:pilot_score}
\end{equation}
where $\ell(\cdot)$ gives the vocabulary index of a specific token.
$P_k(\cdot)$ here may also be regarded as the score of the statement being true, so we can use it to make a binary decision easily with a threshold.
With Eqs.~\eqref{eq:pilot_logits} and~\eqref{eq:pilot_score},~\texttt{Pilot} now can decide from these label logits without autoregressive decoding.
And the Reasoning Gate and Evidence Selector apply their respective thresholds to turn these scores into decisions.

\noindent\textbf{Reasoning Gate.}
We evaluate $\boldsymbol{b}_{\text{reason}}$ using Eq.~\eqref{eq:pilot_score} and compare its reasoning score $p_{k,\text{reason}}$ with the threshold $\theta$:
\begin{equation}
    \begin{aligned}
        p_{k,\text{reason}}
        &=P_k(\text{true}\mid \boldsymbol{s}_k^{\text{Pilot}},\boldsymbol{b}_{\text{reason}}),\\
        c_{k,\text{reason}}&=\mathbb{I}[p_{k,\text{reason}}\geq\theta],
    \end{aligned}
    \label{eq:reasoning_decision}
\end{equation}
where $\mathbb{I}[\cdot]$ is the indicator function and $c_{k,\text{reason}}$ is the reasoning decision.
When $c_{k,\text{reason}}=1$,~\texttt{Jet} proceeds with further CoT, while $c_{k,\text{reason}}=0$ steers it to produce the final answer, corresponding to the CoT and Answer paths in Figure~\ref{fig:pilot_mode_compact}.

\noindent\textbf{Evidence Selector.}
Following the instruction of $c_{k,\text{reason}}$, no matter whether~\texttt{Jet} continues reasoning or proceeds to a final answer, it may still need additional visual evidence.
We therefore evaluate $\boldsymbol{b}_i$ for each unselected image $\boldsymbol{I}_i$, $i\in\mathcal{N}_k$. Again, we use Eq.~\eqref{eq:pilot_score} and compare its evidence score $p_{k,i}$ with the threshold $\tau$:
\begin{equation}
    \begin{aligned}
        p_{k,i}&=P_k(\text{true}\mid \boldsymbol{s}_k^{\text{Pilot}},\boldsymbol{b}_i),\\
        c_{k,i}&=\mathbb{I}[p_{k,i}\geq\tau],
    \end{aligned}
    \label{eq:image_selection}
\end{equation}
where $c_{k,i}=1$ selects image $\boldsymbol{I}_i$ as newly added, while $c_{k,i}=0$ leaves it still unselected.
We collect these decisions for all image candidates as $\mathcal{C}_k=\{c_{k,i}\}_{i\in\mathcal{N}_k}$.
As shown at the bottom of Figure~\ref{fig:pilot_mode_compact}, newly selected images join those already available in $\mathcal{H}_k$ before~\texttt{Jet} reasons or answers.
And their IDs are removed from the unselected set, yielding $\mathcal{N}_{k+1}$ for the next loop:
\begin{equation}
    \mathcal{N}_{k+1}
    =\{i\in\mathcal{N}_k\mid c_{k,i}=0\}.
    \label{eq:delivery_update}
\end{equation}

In Eqs.~\eqref{eq:reasoning_decision} and~\eqref{eq:image_selection}, both $c_{k,\text{reason}}$ and $\mathcal{C}_k=\{c_{k,i}\}_{i\in\mathcal{N}_k}$ are computed from the same state $\boldsymbol{s}_k^{\text{Pilot}}$ using different statements $\boldsymbol{b}$. 
Together, they specify the next action for~\texttt{Jet}, determining whether it should reason and which additional images it should receive.

\subsection{Jet mode for reasoning and answering}
\label{sec_jet}

Guided by $c_{k,\text{reason}}$ and $\mathcal{C}_k$ from~\texttt{Pilot},~\texttt{Jet} forms its input state $\boldsymbol{s}_k^{\text{Jet}}=(\boldsymbol{q}, \mathcal{H}_k, \mathcal{I}_k^{\text{new}})$, where $\mathcal{I}_k^{\text{new}}=\{\boldsymbol{I}_i\vert c_{k,i}=1\}$ is the set of newly selected images.
Conditioned on $\boldsymbol{s}_k^{\text{Jet}}$, the same frozen VLM used as a decision model in~\texttt{Pilot} now performs autoregressive next-token prediction:
\begin{equation}
    \boldsymbol{o}_k=
    \begin{cases}
        \boldsymbol{f}_\phi^{\text{reason}}
        \bigl(\boldsymbol{s}_k^{\text{Jet}}\bigr),
        & c_{k,\text{reason}}=1,\\[2pt]
        \boldsymbol{f}_\phi^{\text{answer}}
        \bigl(\boldsymbol{s}_k^{\text{Jet}}\bigr),
        & c_{k,\text{reason}}=0.
    \end{cases}
    \label{eq_jet_execution}
\end{equation}
Here, $\boldsymbol{o}_k$ denotes the output token sequence, and the superscripts on $\boldsymbol{f}_\phi$ denote the different termination settings of the reasoning and answering processes as seen in Figure~\ref{fig_method}.
Concretely, the reasoning path enables CoT and limits the length of $\boldsymbol{o}_k$ to $\Delta$ tokens, while the answering path disables explicit thinking and generates the final response until an EOS token is produced.

Following Eq.~\eqref{eq_jet_execution}, if $c_{k,\text{reason}}=1$ and $\boldsymbol{o}_k$ reaches a length of $\Delta$ tokens,~\texttt{Jet} will pause and return the newest accumulated CoT context back to~\texttt{Pilot} for the next loop $k+1$:
\begin{equation}
    \mathcal{H}_{k+1}=[\mathcal{H}_k;\mathcal{I}_k^{\text{new}};\boldsymbol{o}_k],
    \label{eq:history_update}
\end{equation}
where $[\cdot;\cdot]$ means item appending, and $\mathcal{H}_{k+1}$ extends the previous history with the newly selected images and reasoning tokens in execution order.
Together with the remaining image IDs $\mathcal{N}_{k+1}$ from Eq.~\eqref{eq:delivery_update}, this gives the updated state $\boldsymbol{s}_{k+1}^{\text{Pilot}}=(\boldsymbol{q},\mathcal{I},\mathcal{H}_{k+1},\mathcal{N}_{k+1})$.
Using this state,~\texttt{Pilot} of the next loop $k+1$ reassesses whether further CoT is needed and which unselected images would help, while taking into account the reasoning conducted by~\texttt{Jet}.
The resulting decisions then again guide~\texttt{Jet}'s next reasoning or answering, continuing the closed loop in Figure~\ref{fig_method}.
And the loop ends when~\texttt{Jet} produces the final answer with the EOS flag or reaches the cumulative output budget.

Through the interaction and interleaving from Eqs.~\eqref{eq:pilot_logits} to~\eqref{eq:history_update},~\textbf{JeVLM} combines fast decisions and autoregressive reasoning within a single frozen VLM to form a System 1.5 paradigm.
The evolving CoT guides both when to reason and which images to use, allowing the model to limit unnecessary reasoning and incorporate relevant evidence as needed.
We next describe how to limit the additional computation and memory needed to support these repeated decisions and transitions between modes.

\subsection{Efficient inference}
\label{sec_efficient_inference}

The loop in Secs.~\ref{sec:pilot_mode} and~\ref{sec_jet} uses repeated judgments and pauses to control reasoning, while directly executing these two modes leads to unnecessary computation and memory overhead.
Thus, we design several techniques to reuse model parameters and cached context, reducing the cost of~\textbf{JeVLM}'s inference.
First, since both modes use the same frozen VLM, we run~\texttt{Pilot} and~\texttt{Jet} in a single inference engine with shared weights to save memory.
Then, within~\texttt{Pilot}, Eqs.~\eqref{eq:reasoning_decision} and~\eqref{eq:image_selection} require processing a common prefix $\boldsymbol{s}_k^\text{Pilot}$ across both the reasoning and image selection requests, so we cache their key and value (KV) states to reuse this computation. Each statement $\boldsymbol{b}_\text{reason}$ or $\boldsymbol{b}_i$ is appended as a suffix.
We also group the reasoning and image selection requests into batches, allowing the inference engine to evaluate several decisions together.
Moreover, when~\textbf{JeVLM} chooses to continue reasoning, both~\texttt{Pilot} and~\texttt{Jet} reuse most of their cached KV from the previous loop, since the new input only adds some tokens and images to the CoT history in Eq.~\eqref{eq:history_update} and removes some unselected image IDs in Eq.~\eqref{eq:delivery_update}.

\subsection{Implementation details}
\label{sec_implementation}

For~\textbf{JeVLM}'s implementation, we use vLLM~\cite{kwon2023efficient} as the inference engine on a single NVIDIA H100 80GB GPU, with~\texttt{Pilot} and~\texttt{Jet} sharing one frozen VLM instance.
For the Reasoning Gate, we provide two configurations in Eq.~\eqref{eq:reasoning_decision}, noted as~\textbf{JeVLM}$^\star$ and~\textbf{JeVLM}.
The accuracy-oriented~\textbf{JeVLM}$^\star$ uses a shared threshold $\theta=0.3$ across all loops.
To further improve inference speed while maintaining accuracy, the fast version~\textbf{JeVLM} keeps $\theta_1=0.3$ for the initial decision and raises $\theta_{2:K}=0.9$ for all later decisions to shorten CoT.
Both configurations use a fixed threshold $\tau=0.1$ for the Evidence Selector in Eq.~\eqref{eq:image_selection}.
We analyze these settings in Secs.~\ref{sec:standard_benchmark} and~\ref{sec:hyperparameter_sensitivity}.
Additionally,~\texttt{Jet} proceeds with an interval of $\Delta=1024$ tokens and an output budget of $128k$ tokens.
See Sec.~\ref{app:execution_settings} of the supplementary material for the inference setting details.

\section{Experiments}
\label{sec:experiments}

\newcommand{\emptybenchmarkscore}{\phantom{00.0}}
\newcommand{\benchmarkgroupseparator}{\hspace{3pt}{\color{black}\vrule width 0.35pt}\hspace{3pt}}

\begin{table*}[t]
    \centering
    \caption{
        Native CoT versus~\textbf{JeVLM} across 3 VLM backbones and 10 benchmarks.
        Bold marks the best result within each backbone.
    }
    \label{tab:original_vs_jevlm}
    \vspace{-0.05in}
    \small
    \setlength{\tabcolsep}{1pt}
    \renewcommand{\arraystretch}{1.0}
    \resizebox{\textwidth}{!}{%
    \begin{tabular}{@{}l*{4}{c}!{\benchmarkgroupseparator}*{7}{c}!{\benchmarkgroupseparator}*{5}{c}@{}}
        \toprule
        \multirow{2}{*}{Method}
        & \multicolumn{4}{c!{\benchmarkgroupseparator}}{Overall}
        & \multicolumn{7}{c!{\benchmarkgroupseparator}}{Video Reasoning}
        & \multicolumn{5}{c}{Image Reasoning} \\
        \cmidrule(lr){2-17}
        & \shortstack{Total\\Avg.$\uparrow$}
        & \shortstack{Lat.\\(s)$\downarrow$}
        & \shortstack{CoT\\($k$ tok.)$\downarrow$}
        & \shortstack{Mem.\\(GB)$\downarrow$}
        & \shortstack{MV\\\cite{li2024mvbench}} & \shortstack{MME-v2\\\cite{fu2026video}}
        & \shortstack{NExT\\\cite{xiao2021next}} & \shortstack{Ego\\\cite{mangalam2023egoschema}}
        & \shortstack{VSI-U\\\cite{yang2025thinking}} & \shortstack{VSTI\\\cite{fan2026vlm}} & Avg.$\uparrow$
        & \shortstack{SP\\\cite{li2026spatialladder}} & \shortstack{Mind\\\cite{wang2026mindcube}}
        & \shortstack{BLINK\\\cite{fu2024blink}} & \shortstack{ERQA\\\cite{team2025gemini}} & Avg.$\uparrow$ \\
        \midrule[0.7pt]
        Qwen3.5-9B~\cite{qwen3.5}
        & 60.43 & 70.90 & 8.27 & \textbf{57.72}
        & 69.75 & 34.00 & 80.50 & 73.00 & 47.60 & 61.68 & 61.09
        & 53.06 & 58.50 & 70.19 & 56.00 & 59.44 \\
        \quad+\textbf{JeVLM}$^\star$
        & \textbf{61.97} & 58.63 & 6.55 & 57.92
        & \textbf{70.00} & \textbf{36.25} & 80.75 & \textbf{73.25} & \textbf{49.57} & 68.23 & \textbf{63.01}
        & \textbf{54.70} & \textbf{59.50} & \textbf{70.40} & 57.00 & \textbf{60.40} \\
        \quad+\textbf{JeVLM}
        & 61.37 & \textbf{49.87} & \textbf{5.60} & 57.79
        & \textbf{70.00} & 35.50 & \textbf{81.50} & \textbf{73.25} & 47.80 & \textbf{68.61} & 62.78
        & 53.94 & 56.25 & 69.39 & \textbf{57.50} & 59.27 \\
        \midrule[0.7pt]
        Qwen3.8-27B~\cite{qwen38}
        & 69.17 & 74.27 & 5.16 & \textbf{70.64}
        & 76.50 & 44.00 & 84.00 & 78.00 & 57.24 & 70.59 & 68.39
        & 55.95 & 77.00 & 82.42 & 66.00 & 70.34 \\
        \quad+\textbf{JeVLM}$^\star$
        & \textbf{70.74} & 76.65 & 5.12 & 73.22
        & \textbf{80.00} & \textbf{45.50} & \textbf{85.25} & \textbf{78.25} & \textbf{60.68} & \textbf{71.48} & \textbf{70.19}
        & \textbf{57.48} & \textbf{79.75} & \textbf{82.81} & \textbf{66.25} & \textbf{71.57} \\
        \quad+\textbf{JeVLM}
        & 69.14 & \textbf{58.69} & \textbf{3.89} & 73.22
        & 79.00 & 44.75 & \textbf{85.25} & 77.75 & 59.68 & 70.91 & 69.56
        & 54.96 & 76.50 & 80.09 & 62.50 & 68.51 \\
        \midrule[0.7pt]
        Gemma4-12B~\cite{team2026gemma}
        & 49.41 & 371.12 & 10.21 & \textbf{64.15}
        & 52.25 & 26.75 & 67.75 & 60.75 & 25.18 & 51.74 & 47.40
        & 43.83 & 52.25 & 62.40 & \textbf{51.25} & 52.43 \\
        \quad+\textbf{JeVLM}$^\star$
        & \textbf{53.11} & 61.50 & 2.71 & 65.01
        & 60.50 & \textbf{30.50} & 73.00 & 61.25 & \textbf{29.88} & \textbf{59.24} & \textbf{52.39}
        & \textbf{44.13} & \textbf{54.50} & \textbf{67.63} & 50.50 & \textbf{54.19} \\
        \quad+\textbf{JeVLM}
        & 52.72 & \textbf{42.29} & \textbf{2.00} & 65.01
        & \textbf{61.00} & 30.00 & \textbf{73.50} & \textbf{61.50} & 28.39 & 59.12 & 52.25
        & 43.52 & 52.75 & 67.42 & 50.00 & 53.42 \\
        \bottomrule
    \end{tabular}%
    }
    \vspace{-0.10in}
\end{table*}

In this section, we first evaluate the effectiveness and efficiency of~\textbf{JeVLM} on video and image reasoning benchmarks in Sec.~\ref{sec:standard_benchmark}.
Then we analyze how~\texttt{Pilot}'s decisions influence the evolving CoT, ablate its two components, and study the hyperparameter settings in Sec.~\ref{sec:analysis_of_jevml}.

\subsection{Standard benchmark evaluation}
\label{sec:standard_benchmark}

We evaluate~\textbf{JeVLM} on 10 benchmarks covering both video and image reasoning.
The video reasoning requires models to relate observations over time, accounting for event order and changes in object states or viewpoints beyond individual frames, while the image reasoning's inputs may contain one or more images and require object perception and spatial understanding.
As shown in Tables~\ref{tab:original_vs_jevlm} and~\ref{tab:advanced_methods}, the 6 video benchmarks are MVBench (MV)~\cite{li2024mvbench}, Video-MME-v2 (MME-v2)~\cite{fu2026video}, NExT-QA (NExT)~\cite{xiao2021next}, EgoSchema (Ego)~\cite{mangalam2023egoschema}, VSI-Bench-U (VSI-U)~\cite{yang2025thinking}, and VSTI-Bench (VSTI)~\cite{fan2026vlm}.
The first 4 cover general video understanding and reasoning, while the latter 2 focus on spatial reasoning across video frames.
And the 4 image reasoning benchmarks are SPBench (SP)~\cite{li2026spatialladder}, MindCube (Mind)~\cite{wang2026mindcube}, BLINK~\cite{fu2024blink}, and ERQA~\cite{team2025gemini}.
The first 2 cover spatial reasoning, the third is about spatial and object perception, while the last focuses on robotics scenes and embodied reasoning.
We follow each benchmark's official scoring rules, except that Video-MME-v2 is reported as question accuracy.
And we randomly choose up to 400 questions per benchmark (4000 questions in total) for evaluation to balance the number of questions across benchmarks and reduce the overall evaluation cost.
Sec.~\ref{app:benchmark_data} describes more details about benchmarking and evaluation.

In the following, we organize the benchmark evaluation into two parts.
The first compares native CoT with~\textbf{JeVLM} under matched settings for each backbone, examining how fast decisions affect reasoning performance and inference costs across different VLMs.
The second compares~\textbf{JeVLM} with recent methods that adapt reasoning or visual evidence during inference, using the same backbone.

\begin{table*}[t]
    \centering
    \definecolor{advancedrankfirst}{RGB}{199,195,255}
    \definecolor{advancedranksecond}{RGB}{220,218,255}
    \definecolor{advancedrankthird}{RGB}{238,237,255}
    \newcommand{\advancedrankone}[1]{\cellcolor{advancedrankfirst}#1}
    \newcommand{\advancedranktwo}[1]{\cellcolor{advancedranksecond}#1}
    \newcommand{\advancedrankthree}[1]{\cellcolor{advancedrankthird}#1}
    \caption{
        Comparison with advanced inference methods using Qwen3.8-27B~\cite{qwen38} as the backbone.
        The best, second-best, and third-best results are highlighted from darker to lighter purple.
    }
    \label{tab:advanced_methods}
    \vspace{-0.05in}
    \small
    \setlength{\tabcolsep}{1pt}
    \renewcommand{\arraystretch}{1.0}
    \resizebox{\textwidth}{!}{%
    \begin{tabular}{@{}l*{4}{c}!{\benchmarkgroupseparator}*{7}{c}!{\benchmarkgroupseparator}*{5}{c}@{}}
        \toprule
        \multirow{2}{*}{Method}
        & \multicolumn{4}{c!{\benchmarkgroupseparator}}{Overall}
        & \multicolumn{7}{c!{\benchmarkgroupseparator}}{Video Reasoning}
        & \multicolumn{5}{c}{Image Reasoning} \\
        \cmidrule(lr){2-17}
        & \shortstack{Total\\Avg.$\uparrow$}
        & \makebox[2.75em][c]{\shortstack{Lat.\\(s)$\downarrow$}}
        & \shortstack{CoT\\($k$ tok.)$\downarrow$}
        & \shortstack{Mem.\\(GB)$\downarrow$}
        & \shortstack{MV\\\cite{li2024mvbench}} & \shortstack{MME-v2\\\cite{fu2026video}}
        & \shortstack{NExT\\\cite{xiao2021next}} & \shortstack{Ego\\\cite{mangalam2023egoschema}}
        & \shortstack{VSI-U\\\cite{yang2025thinking}} & \shortstack{VSTI\\\cite{fan2026vlm}} & Avg.$\uparrow$
        & \shortstack{SP\\\cite{li2026spatialladder}} & \shortstack{Mind\\\cite{wang2026mindcube}}
        & \shortstack{BLINK\\\cite{fu2024blink}} & \shortstack{ERQA\\\cite{team2025gemini}} & Avg.$\uparrow$ \\
        \midrule[0.7pt]
        ReViSe~\cite{xu2026towards}
        & -- & -- & -- & --
        & 36.25 & 18.25 & 28.75 & 31.50 & -- & -- & --
        & -- & -- & -- & -- & -- \\
        VideoSeek~\cite{lin2026videoseek}
        & -- & -- & -- & --
        & 62.00 & 31.50 & 68.75 & 59.50 & 43.10 & 60.76 & 54.27
        & -- & -- & -- & -- & -- \\
        DEER~\cite{yang2026dynamic}
        & \advancedrankthree{69.07} & 64.46 & 4.49 & \advancedrankone{69.82}
        & 76.75 & 42.50 & \advancedrankone{86.00} & \advancedranktwo{78.50} & 54.33 & \advancedrankone{72.48} & 68.43
        & \advancedranktwo{59.56} & 74.50 & \advancedranktwo{80.62} & \advancedranktwo{65.50} & \advancedrankthree{70.05} \\
        VTS-V$^\dagger$~\cite{bai2026multi}
        & 61.93 & \advancedrankthree{60.92} & \advancedrankone{3.09} & 125.23
        & 70.50 & 39.75 & 76.50 & 73.75 & 52.96 & 63.73 & 62.87
        & 49.96 & 65.50 & 68.92 & 57.75 & 60.53 \\
        SOMA$^\ddagger$~\cite{qian2026soma}
        & 68.41 & 65.72 & 4.43 & -- 
        & 77.00 & \advancedrankthree{44.50} & 85.00 & \advancedrankone{80.00} & \advancedrankthree{55.25} & 71.04 & \advancedrankthree{68.80}
        & \advancedrankthree{57.75} & 73.00 & 77.09 & 63.50 & 67.84 \\
        TrimR$^\dagger$~\cite{lin2026trimr}
        & 69.03 & \advancedranktwo{60.74} & \advancedrankthree{4.21} & 85.28
        & \advancedrankthree{77.75} & 41.25 & \advancedranktwo{85.50} & 77.75 & 54.35 & \advancedranktwo{71.85} & 68.08
        & \advancedrankone{60.05} & \advancedrankthree{76.25} & \advancedrankthree{80.54} & \advancedrankthree{65.00} & \advancedranktwo{70.46} \\
        \midrule
        \textbf{JeVLM}$^\star$
        & \advancedrankone{70.74} & 76.65 & 5.12 & \advancedranktwo{73.22}
        & \advancedrankone{80.00} & \advancedrankone{45.50} & \advancedrankthree{85.25} & \advancedrankthree{78.25} & \advancedrankone{60.68} & \advancedrankthree{71.48} & \advancedrankone{70.19}
        & 57.48 & \advancedrankone{79.75} & \advancedrankone{82.81} & \advancedrankone{66.25} & \advancedrankone{71.57} \\
        \textbf{JeVLM}
        & \advancedranktwo{69.14} & \advancedrankone{58.69} & \advancedranktwo{3.89} & \advancedranktwo{73.22}
        & \advancedranktwo{79.00} & \advancedranktwo{44.75} & \advancedrankthree{85.25} & 77.75 & \advancedranktwo{59.68} & 70.91 & \advancedranktwo{69.56}
        & 54.96 & \advancedranktwo{76.50} & 80.09 & 62.50 & 68.51 \\
        \bottomrule
    \end{tabular}%
    }
\end{table*}

\subsubsection{Original VLMs versus JeVLMs}
\label{sec:original_vs_jevml}

\noindent\textbf{Compared variants.}
We apply~\textbf{JeVLM} to Qwen3.5-9B~\cite{qwen3.5}, Qwen3.8-27B-FP8 (denoted as Qwen3.8-27B in the following)~\cite{qwen38}, and Gemma4-12B~\cite{team2026gemma}, respectively. And all these VLMs turn on their ``thinking'' mode and use ``xhigh'' effort once available.
For each backbone, native CoT receives all input images and follows the model's own stopping rule, while~\textbf{JeVLM} uses~\texttt{Pilot} to decide when~\texttt{Jet} should reason and which images it should receive, updating these decisions as the CoT develops.
We include both configurations of~\textbf{JeVLM}$^\star$ and~\textbf{JeVLM} as per Sec.~\ref{sec_implementation}.
During evaluation of each VLM backbone, the three variants share the same model weights, source images or frames, generation sampling parameters, output budget,~\etc.
The only difference is that~\textbf{JeVLM}$^\star$ and~\textbf{JeVLM} additionally use prompts for reasoning decisions and image selection in~\texttt{Pilot}, which don't influence~\texttt{Jet}'s context.
And for~\texttt{Jet}, the standard task prompt is only supplemented with original image sequence IDs before each image to indicate temporal order because sometimes only a subset is observed.
Sec.~\ref{app:execution_settings} details the shared settings and differences among the three variants for each backbone.

\noindent\textbf{Results.}
Table~\ref{tab:original_vs_jevlm} reports the comparisons across the 3 backbones.
Avg. is the mean benchmark score within each reasoning task group, and each metric under Overall is averaged equally across all 10 benchmarks.
Alongside Total Avg., we report latency (Lat., in seconds), thinking and answering tokens (CoT, in $k$ tokens), and GPU memory (Mem., in GB).
For each benchmark, latency and token counts are averaged over questions, while Mem. uses the recorded peak of the benchmark.
Compared with native CoT,~\textbf{JeVLM}$^\star$ consistently improves both video and image reasoning, with larger gains in video reasoning.
Notably, on the two smaller backbones, Qwen3.5-9B and Gemma4-12B, the performance gains are also accompanied by substantially shorter outputs and lower latency.
These observations suggest that~\textbf{JeVLM}$^\star$'s joint control of visual evidence and CoT helps the model focus on relevant information while limiting unnecessary reasoning, potentially alleviating overthinking and repetitive generation in these smaller models~\cite{lazaridis2026neuronfixrepetitionloops}.
For Qwen3.8-27B, the score improvement comes with a slight latency increase and nearly unchanged output length.
Memory usage remains close to native CoT across all backbones.
Moreover, with a higher threshold for continuing CoT as in Sec.~\ref{sec_implementation},~\textbf{JeVLM} further shortens the outputs and reduces latency on every backbone.
It retains higher overall scores than native CoT on the two smaller models and comparable performance on Qwen3.8-27B.
While~\textbf{JeVLM}$^\star$ achieves the highest Total Avg.,~\textbf{JeVLM} offers faster inference with a modest reduction in score, allowing the same frozen VLM to favor either performance or efficiency through a simple threshold adjustment. More analysis is shown in Sec.~\ref{sec:hyperparameter_sensitivity}.
Sec.~\ref{app:additional_analyses} reports per-benchmark scores and latency.

\subsubsection{Comparison with advanced methods}
\label{sec:comparison_with_advanced_methods}

\noindent\textbf{Compared methods.}
We further compare~\textbf{JeVLM}$^\star$ and~\textbf{JeVLM} with recent adaptive inference methods for VLMs, using Qwen3.8-27B~\cite{qwen38} as the common reasoning backbone.
ReViSe~\cite{xu2026towards} and VideoSeek~\cite{lin2026videoseek} adapt the visual evidence used during inference, while DEER~\cite{yang2026dynamic} controls reasoning through confidence-based stopping.
We also include VTS-V~\cite{bai2026multi}, SOMA~\cite{qian2026soma}, and TrimR~\cite{lin2026trimr}, which use auxiliary decision or verification models to guide ongoing reasoning.
We follow the official configurations of the compared methods and use ReViSe's plug-and-play setting for easy implementation.
Both~\textbf{JeVLM}$^\star$ and~\textbf{JeVLM} apply the same settings used in Sec.~\ref{sec:original_vs_jevml}.

\noindent\textbf{Results.}
Table~\ref{tab:advanced_methods} follows the metrics in Table~\ref{tab:original_vs_jevlm}.~\textbf{JeVLM}$^\star$ achieves the highest Total Avg. and is the only method to improve on native Qwen3.8-27B as reported in Table~\ref{tab:original_vs_jevlm}.
Here, ReViSe supports only multiple-choice questions, while VideoSeek requires video inputs, so these results are omitted correspondingly.
Still, with a higher threshold for continuing CoT,~\textbf{JeVLM} ranks second in Total Avg. and achieves the lowest average latency among methods evaluated on all 10 benchmarks.
Note that VTS-V and TrimR use an additional H100 GPU for their auxiliary models (marked with $\dagger$), while SOMA needs to call the Jev API~\cite{almeida2026jev} (marked with $\ddagger$) so we don't report its Mem.
Both~\textbf{JeVLM}$^\star$ and~\textbf{JeVLM} perform decision making and reasoning within a single frozen VLM on one H100, obtaining these results without auxiliary models or API calling.
Sec.~\ref{app:additional_analyses} gives per-benchmark results for the compared methods across all three VLM backbones.

\subsection{Analysis of JeVLM}
\label{sec:analysis_of_jevml}

After showing the promising benchmark evaluation results, we further analyze~\textbf{JeVLM} to understand how its fast decisions contribute to reasoning performance and inference efficiency.
We first examine how~\texttt{Pilot} controls reasoning and visual evidence selection.
Then we assess the contributions of its two components (Reasoning Gate and Evidence Selector) and study how their thresholds affect performance and latency.

\subsubsection{Behavior of Pilot mode}
\label{sec:effectiveness_of_pilot_mode}

In this section, we examine how~\texttt{Pilot} controls reasoning by deciding when~\texttt{Jet} should skip or stop CoT and answer, and how it selects and progressively supplies visual evidence to support reasoning.

\noindent\textbf{Analysis of when to think.}
In the first row of Table~\ref{tab:pilot_behavior}, we summarize early exit statistics from the recorded execution paths of~\textbf{JeVLM} in Table~\ref{tab:original_vs_jevlm}.
The early exit here measures the fraction of questions for which the Reasoning Gate steers~\texttt{Jet} to answer without further CoT.~\textbf{JeVLM} shows higher early exit rates on Qwen3.8-27B~\cite{qwen38} and Gemma4-12B~\cite{team2026gemma} than Qwen3.5-9B~\cite{qwen3.5}.

\begin{table}[t]
    \centering
    \caption{
        \textbf{JeVLM}'s early exit and image use under~\texttt{Pilot} control.
    }
    \label{tab:pilot_behavior}
    \vspace{-0.05in}
    \small
    \setlength{\tabcolsep}{0.7pt}
    \renewcommand{\arraystretch}{1.0}
    \begin{tabular*}{\columnwidth}{@{\extracolsep{\fill}}lccc@{}}
        \toprule
        \parbox[c]{3.6em}{Metric\\(\%)} & Qwen3.5-9B~\cite{qwen3.5} & Qwen3.8-27B~\cite{qwen38} & Gemma4-12B~\cite{team2026gemma} \\
        \midrule
        \makebox[3.6em][l]{Early exit} & 16.25 & 44.65 & 40.20 \\
        \makebox[3.6em][l]{Image use} & 98.12 & 90.68 & 80.44 \\
        \bottomrule
    \end{tabular*}
    \vspace{-0.15in}
\end{table}

\begin{figure*}[t]
    \centering
    \includegraphics[width=\textwidth,pagebox=cropbox,clip]{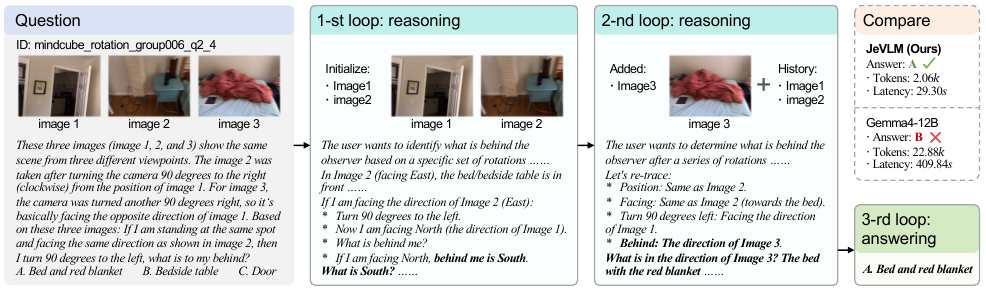}
    \vspace{-0.25in}
    \caption{
        Example of~\textbf{JeVLM}'s progressive visual evidence selection and CoT termination control on a question in MindCube~\cite{wang2026mindcube} based on Gemma4-12B~\cite{team2026gemma}. In the 1st loop,~\texttt{Pilot} starts~\texttt{Jet}'s CoT with images 1 and 2, from which~\texttt{Jet} infers the camera's orientation and the need for the opposite view. Then in the 2nd loop,~\texttt{Pilot} adds image 3, enabling~\texttt{Jet} to identify the objects behind the camera. Finally in the 3rd loop,~\texttt{Pilot} chooses direct answering and~\texttt{Jet} gives the right option using the entire CoT trace.
        CoT excerpts are abbreviated.
    }
    \label{fig:pilot_progressive_evidence}
    \vspace{-0.10in}
\end{figure*}

\noindent\textbf{Analysis of what to see.}
In the second row of Table~\ref{tab:pilot_behavior}, the image use measures the number of images available to~\texttt{Jet} in each loop as a percentage of all input images for that question.
We average this percentage first over loops within a question and then over all questions with multiple input images in the evaluation set used in Sec.~\ref{sec:standard_benchmark}.
The results show that~\texttt{Pilot} reduces average image use across all 3 backbones, most noticeably on Gemma4-12B~\cite{team2026gemma}.
Figure~\ref{fig:pilot_progressive_evidence} further illustrates how~\texttt{Pilot} supplies evidence during reasoning on a MindCube question~\cite{wang2026mindcube}.
Here, the intermediate CoT guides~\texttt{Pilot} to add the missing view when required.
Compared with native CoT, which incorrectly selects the bedside table,~\textbf{JeVLM} answers correctly with 91.0\% fewer output tokens and a $14.0\times$ speedup.
We provide more cases in Sec.~\ref{app:qualitative}.

\subsubsection{Ablation study}
\label{sec:ablation_study}

We next assess the contributions of the Reasoning Gate (Re. Gate) and Evidence Selector (Ev. Sel.) by removing either or both from~\textbf{JeVLM} based on Qwen3.8-27B~\cite{qwen38}, as shown in Table~\ref{tab:pilot_ablation}.
All variants use the same questions, source images or frames, output budget, and decoding settings as in Sec.~\ref{sec:original_vs_jevml}, with all thresholds fixed.
Without Re. Gate,~\texttt{Jet} always begins CoT and follows its native stopping rule, while without Ev. Sel., it receives all images from the original input.
Removing both gives Vanilla.
We average scores and inference costs in the same way as for Table~\ref{tab:original_vs_jevlm}.
Compared with full~\textbf{JeVLM}, removing Re. Gate improves the Avg. score, but increases inference latency in both groups, indicating that the gate primarily contributes to inference efficiency.
Removing Ev. Sel. instead lowers the score with almost no change in inference cost.
With both components,~\textbf{JeVLM} achieves the lowest latency while maintaining a score close to Vanilla and competitive with Qwen3.8-27B backbone as reported in Table~\ref{tab:original_vs_jevlm}.
We also add the accuracy version~\textbf{JeVLM}$^\star$ here as a reference.

\subsubsection{Hyperparameter settings}
\label{sec:hyperparameter_sensitivity}

\begin{table}[t]
    \centering
    \caption{
        Ablations on~\textbf{JeVLM}. Gray marks the reference~\textbf{JeVLM}$^\star$, and bold marks the best results.
    }
    \label{tab:pilot_ablation}
    \vspace{-0.05in}
    \small
    \setlength{\tabcolsep}{0.5pt}
    \renewcommand{\arraystretch}{1.0}
    \begin{tabular*}{\columnwidth}{@{\extracolsep{\fill}}l*{8}{c}@{}}
        \toprule
        \multirow{2}{*}{Variant}
        & \multicolumn{3}{c}{Video Reasoning}
        & \multicolumn{3}{c}{Image Reasoning}
        & \multirow{2}{*}{\shortstack{Total\\Avg.$\uparrow$}}
        & \multirow{2}{*}{\shortstack{Lat.$\downarrow$\\(s)}} \\
        \cmidrule(lr){2-4}\cmidrule(lr){5-7}
        & Avg.$\uparrow$
        & \shortstack{Lat.$\downarrow$\\(s)}
        & \shortstack{CoT$\downarrow$\\($k$ tok.)}
        & Avg.$\uparrow$
        & \shortstack{Lat.$\downarrow$\\(s)}
        & \shortstack{CoT$\downarrow$\\($k$ tok.)}
        & & \\
        \midrule
        \textcolor{black!45}{\textbf{JeVLM}$^\star$}
        & \textcolor{black!45}{70.19} & \textcolor{black!45}{71.28} & \textcolor{black!45}{4.668}
        & \textcolor{black!45}{71.57} & \textcolor{black!45}{84.69} & \textcolor{black!45}{5.790}
        & \textcolor{black!45}{70.74} & \textcolor{black!45}{76.65} \\
        \textbf{JeVLM}
        & 69.56 & \textbf{56.99} & \textbf{3.694} & 68.51 & \textbf{61.25} & \textbf{4.178} & 69.14 & \textbf{58.69} \\
        \midrule
        w/o Re. Gate
        & \textbf{69.78} & 72.34 & 4.657 & \textbf{71.50} & 85.12 & 5.778 & \textbf{70.47} & 77.45 \\
        w/o Ev. Sel.
        & 69.18 & 57.90 & 3.708 & 68.41 & 62.24 & 4.190 & 68.87 & 59.64 \\
        Vanilla
        & 67.98 & 67.54 & 4.349 & 71.17 & 83.97 & 5.670 & 69.26 & 74.11 \\
        \bottomrule
    \end{tabular*}
    \vspace{-0.15in}
\end{table}

This section studies how the thresholds $\theta$ and $\tau$ in Eqs.~\eqref{eq:reasoning_decision} and~\eqref{eq:image_selection} affect reasoning performance and latency.
Table~\ref{tab:threshold_settings} reports Total Avg. and latency of~\textbf{JeVLM} based on Qwen3.8-27B~\cite{qwen38} on the same 10 benchmarks as in Table~\ref{tab:original_vs_jevlm}.
In the first two blocks, we keep $\theta$ and $\tau$ constant across loops and vary one at a time.
$\theta$ is tested with the default $\tau=0.1$ fixed, and $\tau$ with $\theta=0.3$ vice versa.
Based on the results, we choose $(\theta,\tau)=(0.3,0.1)$ for the accuracy-oriented~\textbf{JeVLM}$^\star$.

Since later decisions can use the accumulated CoT to judge whether more reasoning is needed, we test whether raising only the continuation threshold can further reduce latency.
We keep $\theta_1=0.3$ for the 1st loop, and vary $\theta_{2:K}$ for all the following loops as seen in the last block of Table~\ref{tab:threshold_settings}, with $\tau=0.1$ and all other inference settings unchanged.
$\theta_{2:K}=0.7$ gives the highest score with a slightly lower latency, while $0.8$ and $0.9$ further shorten inference with modest score reductions.
Using $\theta_{2:K}=0.9$ for continuation gives the lowest latency while maintaining performance competitive with other methods, so we adopt this setting for~\textbf{JeVLM} in Tables~\ref{tab:original_vs_jevlm} and~\ref{tab:advanced_methods}.

\begin{table}[t]
    \centering
    \caption{
        Hyperparameter settings on $\theta$ and $\tau$.
        In the first two blocks, $\theta$ is shared across loops.
        The last block varies $\theta_{2:K}$ with $\theta_1=0.3$ and $\tau=0.1$ fixed.
        Bold marks the best score and latency in each block.
    }
    \label{tab:threshold_settings}
    \label{tab:shared_threshold_sensitivity}
    \label{tab:continuation_threshold_sensitivity}
    \vspace{-0.05in}
    \small
    \setlength{\tabcolsep}{1.0pt}
    \renewcommand{\arraystretch}{1.0}
    \resizebox{\columnwidth}{!}{%
    \begin{tabular}{@{}l*{5}{c}@{}}
        \toprule
        $\theta$ ($\tau=0.1$) & 0.1 & 0.3 & 0.5 & 0.7 & 0.9 \\
        Avg./Lat.(s)
        & 70.69/76.68 & \textbf{70.74}/76.65 & 70.56/76.13
        & 68.21/68.02 & 58.70/\textbf{29.06} \\
        \midrule
        $\tau$ ($\theta=0.3$) & 0.1 & 0.3 & 0.5 & 0.7 & 0.9 \\
        Avg./Lat.(s)
        & \textbf{70.74}/76.65 & 69.54/76.73 & 68.32/79.60
        & 65.04/75.28 & 65.70/\textbf{72.15} \\
        \midrule
        $\theta_{2:K}$ & 0.3 & 0.5 & 0.7 & 0.8 & 0.9 \\
        Avg./Lat.(s)
        & 70.74/76.65 & 70.67/76.52 & \textbf{70.76}/74.95
        & 70.28/69.99 & 69.14/\textbf{58.69} \\
        \bottomrule
    \end{tabular}%
    }
    \vspace{-0.15in}
\end{table}

\section{Conclusion}
\label{sec:conclusion}

We presented~\textbf{JeVLM}, which derives decisions directly from a VLM's output logits to steer its autoregressive reasoning and visual evidence selection.
The interaction between~\texttt{Pilot} and~\texttt{Jet} lets the model use intermediate CoT to reassess whether to continue reasoning and which observations to add.
This allows evidence to enter when it becomes useful and helps curtail redundant CoT.
Both~\texttt{Pilot} and~\texttt{Jet} share the same frozen VLM parameters, providing an easy realization of System 1.5 without a separate decision model or a new training stage.
Evaluation on 3 VLM backbones and 10 image and video reasoning benchmarks shows that this design offers a favorable balance between answer quality and inference cost compared with native CoT and recent adaptive inference methods for VLMs.

{
    \small
    \bibliographystyle{ieeenat_fullname}
    \bibliography{main}

@String(AAAI = {AAAI})

@article{wei2022chain,
  title={Chain-of-thought prompting elicits reasoning in large language models},
  author={Wei, Jason and Wang, Xuezhi and Schuurmans, Dale and Bosma, Maarten and Xia, Fei and Chi, Ed and Le, Quoc V and Zhou, Denny and others},
  journal={Advances in Neural Information Processing Systems},
  volume={35},
  pages={24824--24837},
  year={2022}
}

@article{liu2023visual,
  title={Visual instruction tuning},
  author={Liu, Haotian and Li, Chunyuan and Wu, Qingyang and Lee, Yong Jae},
  journal={Advances in Neural Information Processing Systems},
  volume={36},
  pages={34892--34916},
  year={2023}
}

@article{shao2024visual,
  title={Visual cot: Advancing multi-modal language models with a comprehensive dataset and benchmark for chain-of-thought reasoning},
  author={Shao, Hao and Qian, Shengju and Xiao, Han and Song, Guanglu and Zong, Zhuofan and Wang, Letian and Liu, Yu and Li, Hongsheng},
  journal={Advances in Neural Information Processing Systems},
  volume={37},
  pages={8612--8642},
  year={2024}
}

@article{zhang2024multimodal,
  title={Multimodal chain-of-thought reasoning in language models},
  author={Zhang, Zhuosheng and Zhang, Aston and Li, Mu and Zhao, Hai and Karypis, George and Smola, Alex},
  journal={Transactions on Machine Learning Research},
  pages={1--25},
  year={2024},
}

@inproceedings{xu2025llava,
  title={Llava-cot: Let vision language models reason step-by-step},
  author={Xu, Guowei and Jin, Peng and Wu, Ziang and Li, Hao and Song, Yibing and Sun, Lichao and Yuan, Li},
  booktitle={Proceedings of the IEEE/CVF International Conference on Computer Vision},
  pages={2087--2098},
  year={2025},
}

@inproceedings{huang2026vision,
  title={Vision-r1: Incentivizing reasoning capability in multimodal large language models},
  author={Huang, Wenxuan and Jia, Bohan and Cao, Shaosheng and Ye, Zheyu and Xu, Zhe and Hu, Yao and Lin, Shaohui and others},
  booktitle={Proceedings of the International Conference on Learning Representations},
  volume={2026},
  pages={63794--63812},
  year={2026}
}

@inproceedings{man2025argus,
  title={Argus: Vision-centric reasoning with grounded chain-of-thought},
  author={Man, Yunze and Huang, De-An and Liu, Guilin and Sheng, Shiwei and Liu, Shilong and Gui, Liang-Yan and Kautz, Jan and Wang, Yu-Xiong and Yu, Zhiding},
  booktitle={Proceedings of the IEEE/CVF Conference on Computer Vision and Pattern Recognition},
  pages={14268--14280},
  year={2025},
}

@article{bai2025univg,
  title={Univg-r1: Reasoning guided universal visual grounding with reinforcement learning},
  author={Bai, Sule and Li, Mingxing and Liu, Yong and Tang, Jing and Zhang, Haoji and Sun, Lei and Chu, Xiangxiang and Tang, Yansong},
  journal={arXiv preprint arXiv:2505.14231},
  year={2025}
}

@article{feng2026video,
  title={Video-r1: Reinforcing video reasoning in mllms},
  author={Feng, Kaituo and Gong, Kaixiong and Li, Bohao and Guo, Zonghao and Wang, Yibing and Peng, Tianshuo and Wu, Junfei and Zhang, Xiaoying and Wang, Benyou and Yue, Xiangyu},
  journal={Advances in Neural Information Processing Systems},
  volume={38},
  pages={99114--99137},
  year={2026}
}

@article{wang2026videorft,
  title={Videorft: Incentivizing video reasoning capability in mllms via reinforced fine-tuning},
  author={Wang, Qi and Yu, Yanrui and Yuan, Ye and Mao, Rui and Zhou, Tianfei},
  journal={Advances in Neural Information Processing Systems},
  volume={38},
  pages={4350--4376},
  year={2026}
}

@inproceedings{shou2026halo,
  title={Halo: A unified vision-language-action model for embodied multimodal chain-of-thought reasoning},
  author={Shou, Quanxin and Zhu, Fangqi and Chen, Shawn and Yan, Puxin and Yan, Zhengyang and Miao, Yikun and Pang, Xiaoyi and Hong, Zicong and Shi, Ruikai and Huang, Hao and others},
  booktitle={Proceedings of the International Conference on Machine Learning},
  volume={306},
  pages={112742--112759},
  year={2026}
}

@article{chen2026seek,
  title={Seek-and-View Reasoning for Multi-View Spatial Understanding},
  author={Chen, Qixiang and Zhang, Cheng and Ke, Fucai and Fu, Chi-Wing and Cai, Jianfei and Ye, Jingwen},
  journal={arXiv preprint arXiv:2610.11810},
  year={2026}
}

@inproceedings{zhang2026make,
  title={Make geometry matter for spatial reasoning},
  author={Zhang, Shihua and Shen, Qiuhong and Wang, Shizun and Pan, Tianbo and Wang, Xinchao},
  booktitle={Proceedings of the European Conference on Computer Vision},
  pages={231--249},
  year={2026},
}

@article{zhang2026system,
  title={From system 1 to system 2: A survey of reasoning large language models},
  author={Zhang, Duzhen and Li, Zhong-Zhi and Zhang, Ming-Liang and Zhang, Jiaxin and Liu, Zengyan and Yao, Yuxuan and Xu, Haotian and Zheng, Junhao and Chen, Xiuyi and Zhang, Yingying and others},
  journal={IEEE Transactions on Pattern Analysis and Machine Intelligence},
  volume={48},
  number={3},
  pages={3335-3354},
  year={2026},
}

@misc{almeida2026jev,
  author={Diogo Almeida},
  title={Introducing {System One Models} \& {Jev}},
  year={2026},
  month=sep,
  howpublished={TypeSafe AI Blog},
  url={https://typesafe.ai/blog/introducing-system-one-models-and-jev}
}

@article{zhuang2026startlux,
  title={StartLux-Decision: AutoThink Decision Models with Reinforcement Learning for Calibrated Deliberative Decisions},
  author={Zhuang, Xialie and Su, Zunhai and Pan, Jia and Wong, Ngai and Chen, Guanhua and Kuo, Chuan-Wei},
  journal={arXiv preprint arXiv:2610.17309},
  year={2026}
}

@article{zhang2026anyjev,
  title={AnyJev technical report},
  author={Zhang, Jiamu and Yang, Tianze and Shi, Yucheng and Chen, Evan and Nie, Zixiang and Wan, Kelly and Hong, Liangjie and Liu, Ninghao and Wu, Liang},
  journal={arXiv preprint arXiv:2610.00831},
  year={2026}
}

@article{yu2026visual,
  title={Visual Jev: Accurate and efficient decisions from shared visual context},
  author={Yu, Guanxu and Yao, Yuhang},
  journal={arXiv preprint arXiv:2609.25845},
  year={2026}
}

@article{li2026jeva,
  title={Jeva: System One Models from First Principles},
  author={Li, Qi and Wang, Xinchao},
  journal={arXiv preprint arXiv:2610.18773},
  year={2026}
}

@article{deusser2026evaluating,
  title={Evaluating and benchmarking the System One model Jev},
  author={Deu{\ss}er, Tobias and Sparrenberg, Lorenz and Sifa, Rafet},
  journal={arXiv preprint arXiv:2609.37647},
  year={2026}
}

@article{li2026specialized,
  title={Specialized Decision Models vs. General-Purpose LLMs: Benchmarking Jev Across Knowledge, Reasoning, and Multilingual Tasks},
  author={Li, Xing and Chang, Qingcheng and Ning, Jinzhong and Xu, Changfeng and Zhang, Shenlong and Zhang, Yijia and Luo, Ling and Lin, Hongfei},
  journal={arXiv preprint arXiv:2610.11978},
  year={2026}
}

@article{stanovich200024,
  title={Individual differences in reasoning: implications for the rationality debate?},
  author={Stanovich, Keith E and West, Richard F},
  journal={Behavioral and Brain Sciences},
  volume={23},
  pages={645--665},
  year={2000}
}

@article{kahneman2003perspective,
  title={A perspective on judgment and choice: mapping bounded rationality.},
  author={Kahneman, Daniel},
  journal={American Psychologist},
  volume={58},
  number={9},
  pages={697},
  year={2003},
}

@article{zhu2026videojev,
  title={VideoJev: System One Model for Video Understanding and Interaction},
  author={Zhu, Yuhan and Zeng, Xiangyu and Si, Qingyi and Yang, Chenxu and Li, Yifei and Qin, Luozheng and Zhou, Junhao and Yao, Dingyu and Zhang, Jun and Qin, Chuanyu and others},
  journal={arXiv preprint arXiv:2610.18615},
  year={2026}
}

@article{qin2026mjev,
  title={MJev-Spatial: System One Spatial Intelligence via Native Attention Matching},
  author={Qin, Luozheng and Zhu, Yuhan and Zhou, Changhai and Qiao, Qian and Gao, Jun and Zhou, Yuhua and Zhang, Harry and Zeng, Xiangyu and Liu, Yuxuan and Chen, Kaijie and others},
  journal={arXiv preprint arXiv:2610.22276},
  year={2026}
}

@article{li2026llm2jev,
  title={LLM2Jev: LLMs Are Already Jev-Style Decision Models--When and How to Fine-Tune Them},
  author={Li, Yinheng and Wagle, Justin},
  journal={arXiv preprint arXiv:2610.02076},
  year={2026}
}

@article{fang2026thinkless,
  title={Thinkless: Llm learns when to think},
  author={Fang, Gongfan and Ma, Xinyin and Wang, Xinchao},
  journal={Advances in neural information processing systems},
  volume={38},
  pages={151268--151295},
  year={2026}
}

@inproceedings{zhang2025adaptthink,
  title={Adaptthink: Reasoning models can learn when to think},
  author={Zhang, Jiajie and Lin, Nianyi and Hou, Lei and Feng, Ling and Li, Juanzi},
  booktitle={Proceedings of the Conference on Empirical Methods in Natural Language Processing},
  pages={3716--3730},
  year={2025}
}

@article{tu2026learning,
  title={Learning when to think: Shaping adaptive reasoning in r1-style models via multi-stage rl},
  author={Tu, Songjun and Lin, Jiahao and Zhang, Qichao and Tian, Xiangyu and Li, Linjing and Lan, Xiangyuan and Zhao, Dongbin},
  journal={Advances in Neural Information Processing Systems},
  volume={38},
  pages={15181--15207},
  year={2026}
}

@article{wang2026think,
  title={Think or Not? Selective Reasoning via Reinforcement Learning for Vision-Language Models},
  author={Wang, Jiaqi and Lin, Kevin Qinghong and Cheng, James and Shou, Mike Zheng},
  journal={Advances in Neural Information Processing Systems},
  volume={38},
  pages={111196--111234},
  year={2026}
}

@article{liu2026videoauto,
  title={Videoauto-r1: Video auto reasoning via thinking once, answering twice},
  author={Liu, Shuming and Zhuge, Mingchen and Zhao, Changsheng and Chen, Jun and Wu, Lemeng and Liu, Zechun and Zhu, Chenchen and Cai, Zhipeng and Zhou, Chong and Liu, Haozhe and others},
  journal={arXiv preprint arXiv:2601.05175},
  year={2026}
}

@article{yang2026think,
  title={Think Fast and Slow: Step-Level Cognitive Depth Adaptation for LLM Agents},
  author={Yang, Ruihan and Ye, Fanghua and We, Xiang and Zhao, Ruoqing and Luo, Kang and Xu, Xinbo and Zhao, Bo and Ma, Ruotian and Wang, Shanyi and Tu, Zhaopeng and others},
  journal={arXiv preprint arXiv:2602.12662},
  year={2026}
}

@article{wang2026system,
  title={System-1.5 reasoning: Traversal in language and latent spaces with dynamic shortcuts},
  author={Wang, Xiaoqiang and Wang, Suyuchen and Zhu, Yun and Liu, Bang},
  journal={Advances in Neural Information Processing Systems},
  volume={38},
  pages={65328--65351},
  year={2026}
}

@article{gan2026sansi,
  title={SanSi: A Looped Typed Decision Model for System 1.5 Thinking},
  author={Gan, Shuyu and Lee, Young-Jun and Kang, Dongyeop},
  journal={arXiv preprint arXiv:2610.07730},
  year={2026}
}

@article{qian2026soma,
  title={SOMA: Continuous Monitoring and Intervention for System Two Reasoning with System One Models},
  author={Qian, Ruizhi and Shi, Lei and Hu, Tianyu and Yan, Bo and Wang, Song and Tian, Yu},
  journal={arXiv preprint arXiv:2610.26793},
  year={2026}
}

@inproceedings{yang2026dynamic,
  title={Dynamic early exit in reasoning models},
  author={Yang, Chenxu and Si, Qingyi and Duan, Yongjie and Zhu, Zheliang and Zhu, Chenyu and Li, Qiaowei and Chen, Minghui and Lin, Zheng and Wang, Weipinng},
  booktitle={Proceedings of the International Conference on Learning Representations},
  pages={88170--88210},
  year={2026}
}

@inproceedings{sun2026stop,
  title={Stop when enough: Adaptive early-stopping for chain-of-thought reasoning},
  author={Sun, Renliang and Cheng, Wei and Li, Dawei and Chen, Haifeng and Wang, Wei},
  booktitle={Proceedings of the Annual Meeting of the Association for Computational Linguistics},
  pages={27250--27268},
  volume={1},
  year={2026}
}

@inproceedings{lin2026trimr,
  title={TrimR: Verifier-based Training-Free Thinking Trimming for Efficient Test-Time Scaling},
  author={Lin, Weizhe and Li, Xing and Yang, Zhiyuan and Fu, Xiaojin and Zhen, Huiling and Wang, Yaoyuan and Yu, Xianzhi and Liu, Wulong and Li, Xiaosong and Yuan, Mingxuan},
  booktitle={Proceedings of the International Conference on Learning Representations},
  pages={18235--18258},
  year={2026}
}

@inproceedings{yue2026mars,
  title={Mars: Multimodal adaptive reasoning model for avoiding overthinking},
  author={Yue, Tan and Wu, Qiong and Zhao, Dongyan},
  booktitle={Proceedings of the AAAI Conference on Artificial Intelligence},
  volume={40},
  number={41},
  pages={34539--34547},
  year={2026}
}

@inproceedings{bi2026think,
  title={When to think and when to look: Uncertainty-guided lookback},
  author={Bi, Jing and Bellos, Filippos and Guo, Junjia and Li, Yayuan and Huang, Chao and Tang, Yunlong and Song, Luchuan and Liang, Susan and Zhang, Zhongfei and Corso, Jason J and others},
  booktitle={Proceedings of the IEEE/CVF Conference on Computer Vision and Pattern Recognition},
  pages={5104--5113},
  year={2026}
}

@inproceedings{li2026aim,
  title={AIM-CoT: Active Information-driven Multimodal Chain-of-Thought for Vision-Language Reasoning},
  author={Li, Xiping and Ma, Jianghong},
  booktitle={Proceedings of the Annual Meeting of the Association for Computational Linguistics},
  pages={26656--26681},
  volume={1},
  year={2026}
}

@inproceedings{liu2026let,
  title={Let’s think with images efficiently! an interleaved-modal chain-of-thought reasoning framework with dynamic and precise visual thoughts},
  author={Liu, Xu and Zhang, Yongheng and Chen, Qiguang and Li, Yao and Wang, Sheng and Qin, Libo},
  booktitle={Proceedings of the AAAI Conference on Artificial Intelligence},
  volume={40},
  number={38},
  pages={32213--32221},
  year={2026}
}

@inproceedings{hu2026tvi,
  title={TVI-CoT: Text-Visual Interleaved Chain-of-Thought Reasoning for Multimodal Understanding},
  author={Hu, Lianyu and Ma, Xiaoyu and Liao, Zeqin and Liu, Yang},
  booktitle={Proceedings of the International Conference on Machine Learning},
  year={2026}
}

@inproceedings{liu2026reasoning,
  title={Reasoning within the mind: Dynamic multimodal interleaving in latent space},
  author={Liu, Chengzhi and Yang, Yuzhe and Fan, Yue and Wei, Qingyue and Liu, Sheng and Wang, Xin Eric},
  booktitle={Proceedings of the IEEE/CVF Conference on Computer Vision and Pattern Recognition},
  pages={9225--9236},
  year={2026}
}

@article{zhang2026see,
  title={See It, Say It, Sorted: An Iterative Training-Free Framework for Visually-Grounded Multimodal Reasoning in LVLMs},
  author={Zhang, Yongchang and Ma, Oliver and Liu, Tianyi and Zhou, Guangquan and Chen, Yang},
  journal={arXiv preprint arXiv:2602.21497},
  year={2026}
}

@article{jeddi2026avis,
  title={AVIS: Adaptive Test-Time Scaling for Vision-Language Models},
  author={Jeddi, Ahmadreza and Le, Minh Ngoc and Kazerouni, Amirhossein and Karaimer, Hakki Can and Nguyen, Hue and Mohomed, Iqbal and Brudno, Michael and Levinshtein, Alex and Derpanis, Konstantinos G and Taati, Babak and others},
  journal={arXiv preprint arXiv:2606.11576},
  year={2026}
}

@inproceedings{li2026spatialladder,
  title={Spatialladder: Progressive training for spatial reasoning in vision-language models},
  author={Li, Hongxing and Li, Dingming and Wang, Zixuan and Yan, Yuchen and Wu, Hang and Zhang, Wenqi and Shen, Yongliang and Lu, Weiming and Xiao, Jun and Zhuang, Yueting},
  booktitle={Proceedings of the International Conference on Learning Representations},
  volume={2026},
  pages={76566--76592},
  year={2026}
}

@article{fu2026video,
  title={Video-MME-v2: Towards the next stage in benchmarks for comprehensive video understanding},
  author={Fu, Chaoyou and Yuan, Haozhi and Dong, Yuhao and Zhang, Yi-Fan and Shen, Yunhang and Hu, Xiaoxing and Li, Xueying and Su, Jinsen and Long, Chengwu and Xie, Xiaoyao and others},
  journal={arXiv preprint arXiv:2604.05015},
  year={2026}
}

@inproceedings{wang2026mindcube,
  title={Mindcube: Spatial mental modeling from limited views},
  author={Wang, Qineng and Yin, Baiqiao and Zhang, Pingyue and Zhang, Jianshu and Wang, Kangrui and Wang, Zihan and Zhang, Jieyu and Chandrasegaran, Keshigeyan and Liu, Han and Krishna, Ranjay and Xie, Saining and Wu, Jiajun and Li, Fei-Fei and Li, Manling},
  booktitle={Proceedings of the International Conference on Learning Representations},
  pages={1--64},
  year={2026},
}

@article{team2025gemini,
  title={Gemini robotics: Bringing ai into the physical world},
  author={Team, Gemini Robotics and Abeyruwan, Saminda and Ainslie, Joshua and Alayrac, Jean-Baptiste and Arenas, Montserrat Gonzalez and Armstrong, Travis and Balakrishna, Ashwin and Baruch, Robert and Bauza, Maria and Blokzijl, Michiel and others},
  journal={arXiv preprint arXiv:2503.20020},
  year={2025}
}

@inproceedings{fu2024blink,
  title={Blink: Multimodal large language models can see but not perceive},
  author={Fu, Xingyu and Hu, Yushi and Li, Bangzheng and Feng, Yu and Wang, Haoyu and Lin, Xudong and Roth, Dan and Smith, Noah A and Ma, Wei-Chiu and Krishna, Ranjay},
  booktitle={Proceedings of the European Conference on Computer Vision},
  pages={148--166},
  year={2024},
}

@inproceedings{yang2025thinking,
  title={Thinking in space: How multimodal large language models see, remember, and recall spaces},
  author={Yang, Jihan and Yang, Shusheng and Gupta, Anjali W and Han, Rilyn and Fei-Fei, Li and Xie, Saining},
  booktitle={Proceedings of the IEEE/CVF Conference on Computer Vision and Pattern Recognition},
  pages={10632--10643},
  year={2025},
}

@inproceedings{fan2026vlm,
  title={Vlm-3r: Vision-language models augmented with instruction-aligned 3d reconstruction},
  author={Fan, Zhiwen and Zhang, Jian and Li, Renjie and Zhang, Junge and Chen, Runjin and Hu, Hezhen and Wang, Kevin and Wang, Peihao and Qu, Huaizhi and Zhou, Shijie and others},
  booktitle={Proceedings of the IEEE/CVF Conference on Computer Vision and Pattern Recognition},
  pages={31054--31065},
  year={2026}
}

@inproceedings{li2024mvbench,
  title={Mvbench: A comprehensive multi-modal video understanding benchmark},
  author={Li, Kunchang and Wang, Yali and He, Yinan and Li, Yizhuo and Wang, Yi and Liu, Yi and Wang, Zun and Xu, Jilan and Chen, Guo and Luo, Ping and others},
  booktitle={Proceedings of the IEEE/CVF Conference on Computer Vision and Pattern Recognition},
  pages={22195--22206},
  year={2024}
}

@article{mangalam2023egoschema,
  title={Egoschema: A diagnostic benchmark for very long-form video language understanding},
  author={Mangalam, Karttikeya and Akshulakov, Raiymbek and Malik, Jitendra},
  journal={Advances in Neural Information Processing Systems},
  volume={36},
  pages={46212--46244},
  year={2023}
}

@inproceedings{xiao2021next,
  title={Next-qa: Next phase of question-answering to explaining temporal actions},
  author={Xiao, Junbin and Shang, Xindi and Yao, Angela and Chua, Tat-Seng},
  booktitle={Proceedings of the IEEE/CVF Conference on Computer Vision and Pattern Recognition},
  pages={9772--9781},
  year={2021},
}

@inproceedings{xu2026towards,
  title={Towards Sparse Video Understanding and Reasoning},
  author={Xu, Chenwei and Ye, Zhen and Wu, Shang and Li, Weijian and Wang, Zihan and Xia, Zhuofan and Lu, Lie and Maneriker, Pranav and Du, Fan and Li, Manling and Liu, Han},
  booktitle={Proceedings of the IEEE/CVF Conference on Computer Vision and Pattern Recognition},
  pages={11357-11368},
  year={2026}
}

@inproceedings{lin2026videoseek,
  title={VideoSeek: Long-Horizon Video Agent with Tool-Guided Seeking},
  author={Lin, Jingyang and Wu, Jialian and Liu, Jiang and Sun, Ximeng and Wang, Ze and Yu, Xiaodong and Luo, Jiebo and Liu, Zicheng and Barsoum, Emad},
  booktitle={Proceedings of the IEEE/CVF Conference on Computer Vision and Pattern Recognition},
  pages={5465-5475},
  year={2026},
}

@article{bai2026multi,
  title={Multi-step visual reasoning with visual tokens scaling and verification},
  author={Bai, Tianyi and Hu, Zengjie and Sun, Fupeng and Jiantao, Qiu and Jiang, Yizhen and He, Guangxin and Zeng, Bohan and He, Conghui and Yuan, Binhang and Zhang, Wentao},
  journal={Advances in Neural Information Processing Systems},
  volume={38},
  pages={74554--74592},
  year={2026}
}

@article{fu2024efficiently,
  title={Efficiently scaling llm reasoning with certaindex},
  author={Fu, Yichao and Chen, Junda and Zhu, Siqi and Fu, Zheyu and Dai, Zhongdongming and Zhuang, Yonghao and Ma, Yian and Qiao, Aurick and Rosing, Tajana and Stoica, Ion and Zhang, Hao},
  journal={Advances in Neural Information Processing Systems},
  volume={38},
  pages={141987--142025},
  year={2025}
}

@misc{qwen38,
    title = {{Qwen3.8-Max}: A New Bar for Coding and Cowork},
    url = {https://qwen.ai/blog?id=qwen3.8},
    author = {{Qwen Team}},
    month = {August},
    year = {2026}
}

@misc{qwen3.5,
    title  = {{Qwen3.5}: Towards Native Multimodal Agents},
    author = {{Qwen Team}},
    month  = {February},
    year   = {2026},
    url    = {https://qwen.ai/blog?id=qwen3.5}
}

@article{team2026gemma,
  title={Gemma 4 technical report},
  author={Team, Gemma and Abd, Sherif El and Aggarwal, Vaibhav and Algayres, Robin and Andreev, Alek and Bachem, Olivier and Ballantyne, Ian and Brick, Cormac and C{\u{a}}rbune, Victor and Casbon, Michelle and others},
  journal={arXiv preprint arXiv:2607.02770},
  year={2026}
}

@inproceedings{kwon2023efficient,
  title={Efficient memory management for large language model serving with pagedattention},
  author={Kwon, Woosuk and Li, Zhuohan and Zhuang, Siyuan and Sheng, Ying and Zheng, Lianmin and Yu, Cody Hao and Gonzalez, Joseph and Zhang, Hao and Stoica, Ion},
  booktitle={Proceedings of the Symposium on Operating Systems Principless},
  pages={611--626},
  year={2023}
}

@article{lazaridis2026neuronfixrepetitionloops,
  title={When can one neuron fix repetition loops in LLMs?},
  author={Lazaridis, Aristotelis and Sharma, Aman and Bates, Dylan and King, Brian and Lu, Vincent and FitzGerald, Jack},
  journal={arXiv preprint arXiv:2606.13705},
  year={2026}
}

@article{liu2026jeveration,
  title   = {Jeveration: System One Models Now Generate},
  author  = {Liu, Yuhe and Li, Qi and Zhang, Shihua and Wang, Xinchao},
  journal = {arXiv preprint arXiv:2611.24738},
  year    = {2026}
}

@article{li2026so,
  title={SO-Arena: Benchmarking the Capability Spectrum and Reliability of System One Models},
  author={Li, Lichen and Dong, Ziping and Feng, Sicheng and Li, Qi and Wang, Xinchao},
  journal={arXiv preprint arXiv:2611.15777},
  year={2026}
}
}

\clearpage
\ifdefined\backrefsetup\backrefsetup{disable}\fi
\ifdefined\jevlmUseSupplementReferences\jevlmUseSupplementReferences\fi
\pagenumbering{arabic}
\pdfstringdefDisableCommands{\def\thepage{S\arabic{page}}}
\maketitlesupplementary
\appendix
\setcounter{table}{0}
\setcounter{figure}{0}
\setcounter{equation}{0}
\renewcommand{\thetable}{S\arabic{table}}
\renewcommand{\thefigure}{S\arabic{figure}}
\renewcommand{\theequation}{S\arabic{equation}}
\renewcommand{\theHtable}{supp.\arabic{table}}
\renewcommand{\theHfigure}{supp.\arabic{figure}}
\renewcommand{\theHequation}{supp.\arabic{equation}}
\setlength{\dbltextfloatsep}{8pt plus 2pt minus 2pt}
\setlength{\dblfloatsep}{6pt plus 2pt minus 2pt}
\setlength{\textfloatsep}{8pt plus 2pt minus 2pt}
\renewcommand{\dblfloatpagefraction}{0.9}

Section~\ref{app:implementation} describes~\textbf{JeVLM}'s inference loop and prompts, and Section~\ref{app:experimental_setup} outlines the evaluation protocol.
Section~\ref{app:additional_analyses} compares per-benchmark scores and latency across all VLM backbones and advanced methods, and Section~\ref{app:qualitative} shows how~\texttt{Jet} uses newly selected images within several additional cases.

\section{JeVLM inference}
\label{app:implementation}

\subsection{The Pilot-Jet inference loop}
\label{app:inference_algorithm}
\label{app:input_protocol}
\label{app:pilot_details}

\newcounter{suppalgorithm}
\renewcommand{\thesuppalgorithm}{S\arabic{suppalgorithm}}
As shown in Figure~\ref{fig_method},~\textbf{JeVLM} uses a single frozen VLM for fast decisions in~\texttt{Pilot} mode and for reasoning or answering in~\texttt{Jet} mode.
Algorithm~\ref{alg:supp_inference} summarizes the inference loop:

\begin{center}
    \refstepcounter{suppalgorithm}\label{alg:supp_inference}
    \small
    \renewcommand{\arraystretch}{1.0}
    \newcommand{\algfullrow}[1]{\multicolumn{2}{@{}l@{}}{#1}}
    \begin{tabular*}{\linewidth}{@{}l@{\extracolsep{\fill}}>{\footnotesize}r@{}}
        \toprule
        \algfullrow{\normalsize\textbf{Algorithm~\thesuppalgorithm}\quad \textbf{JeVLM} inference} \\
        \midrule
        \algfullrow{\begin{tabular}{@{}l@{\hspace{0.8em}}l@{}}
            \textbf{Input} & Question $\boldsymbol{q}$, $M$ images $\mathcal{I}$ \\
            \textbf{Thresholds} & Reasoning Gate $(\theta_1,\theta_{2:K})$, Evidence Selector $\tau$ \\
            \multicolumn{2}{@{}l@{}}{\textbf{Interval}\enspace $\Delta$ CoT tokens\quad
                \textbf{Budget}\enspace $B$ total output tokens for~\texttt{Jet}}
        \end{tabular}} \\
        \addlinespace[3pt]
        \algfullrow{$k\gets1,\quad r\gets B,\quad \mathcal{H}_1\gets\emptyset,\quad \mathcal{N}_1\gets\{1,\ldots,M\}$} \\
        \textbf{while} $r>0$ \textbf{do} & \\
        \addlinespace[2pt]
        \algfullrow{\quad\makebox[4em][l]{\texttt{Pilot}}$\boldsymbol{s}_k^{\text{Pilot}}\gets(\boldsymbol{q},\mathcal{I},\mathcal{H}_k,\mathcal{N}_k)$} \\
        \qquad Compute $c_{k,\text{reason}}$ with $\theta_1$ if $k=1$, else $\theta_{2:K}$ & Eq.~\eqref{eq:reasoning_decision} \\
        \qquad At $k=1$, apply the initial rules for $\{c_{1,i}\}_{i\in\mathcal{N}_1}$ & Sec.~\ref{app:image_initialization} \\
        \qquad For $k>1$, compute $\{c_{k,i}\}_{i\in\mathcal{N}_k}$ with $\tau$ & Eq.~\eqref{eq:image_selection} \\
        \algfullrow{\qquad $\mathcal{I}_k^{\text{new}}\gets\{\boldsymbol{I}_i\mid i\in\mathcal{N}_k,\,c_{k,i}=1\}$} \\
        \algfullrow{\qquad Send $\mathcal{I}_k^{\text{new}}$ to~\texttt{Jet} in input order} \\
        \qquad $\mathcal{N}_{k+1}\gets\{i\in\mathcal{N}_k\mid c_{k,i}=0\}$ & Eq.~\eqref{eq:delivery_update} \\
        \addlinespace[3pt]
        \algfullrow{\quad\makebox[4em][l]{\texttt{Jet}}$\boldsymbol{s}_k^{\text{Jet}}\gets(\boldsymbol{q},\mathcal{H}_k,\mathcal{I}_k^{\text{new}}),\quad \boldsymbol{o}_k\gets[\,]$} \\
        \qquad Enable thinking exactly when $c_{k,\text{reason}}=1$ & Eq.~\eqref{eq_jet_execution} \\
        \qquad \textbf{repeat} & \\
        \algfullrow{\hspace{3em}Append the next token to $\boldsymbol{o}_k$, set $r\gets r-1$} \\
        \algfullrow{\qquad \textbf{until} EOS, $r=0$, or ($|\boldsymbol{o}_k|=\Delta$ and~\texttt{Jet} is still reasoning)} \\
        \algfullrow{\qquad \textbf{if} EOS was emitted or $r=0$ \textbf{then break}} \\
        \addlinespace[3pt]
        \quad $\mathcal{H}_{k+1}\gets[\mathcal{H}_k;\mathcal{I}_k^{\text{new}};\boldsymbol{o}_k],\quad k\gets k+1$ & Eq.~\eqref{eq:history_update} \\
        \textbf{end while} & \\
        \algfullrow{\textbf{return} the answer tokens emitted by~\texttt{Jet}} \\
        \bottomrule
    \end{tabular*}
\end{center}

\noindent In loop $k$,~\texttt{Jet} receives the images selected by~\texttt{Pilot} and either reasons ($c_{k,\text{reason}}=1$) or answers directly ($c_{k,\text{reason}}=0$).
If~\texttt{Jet} is still reasoning after $\Delta$ new CoT tokens, it returns the updated history $\mathcal{H}_{k+1}$ to~\texttt{Pilot} for the next loop.
Inference ends when~\texttt{Jet} emits the end-of-sequence (EOS) token or the remaining budget $r$ reaches 0.

\subsection{Initial image selection}
\label{app:image_initialization}

With one image ($M=1$),~\texttt{Jet} receives $\boldsymbol{I}_1$ directly and~\texttt{Pilot} uses only the Reasoning Gate.
For $M>1$, the first loop includes images with $p_{1,i}\geq\tau$ (\ie$c_{1,i}=1$).
Furthermore, some questions may specify reference images or video frames, for example to compare images or define a viewpoint, then we set these references also as $c_{1,i}=1$.
Notably, when the reference is \emph{frame $a$} in a video, we select the sampled frame closest to that relative position. The sampling strategy is introduced in Sec.~\ref{app:benchmark_data}.
If the question names no reference and all image scores are below $\tau$, we send all $M$ images.
In later loops,~\texttt{Pilot} applies only the threshold in Eq.~\eqref{eq:image_selection} to unselected images.

\subsection{Pilot decision prompts}
\label{app:decision_context}
\label{app:decision_criteria}

The Reasoning Gate and Evidence Selector in~\texttt{Pilot} use the same frozen VLM (Figure~\ref{fig:pilot_mode_compact}).
The gate asks whether~\texttt{Jet} needs further CoT ($\boldsymbol{b}_{\text{reason}}$). For each candidate image $\boldsymbol{I}_i$, the selector asks whether seeing it would help~\texttt{Jet} answer ($\boldsymbol{b}_i$).
Table~\ref{tab:supp_decision_prompts} shows both prompts. Each begins with the shared system instruction and evidence, then gives the corresponding statement and its A/B options.
Specifically, in~\texttt{\#~Evidence}, the bracketed text represents the question $\boldsymbol{q}$, images $\mathcal{I}$, and history $\mathcal{H}_k$.
The numbers in brackets after \texttt{Delivered original image IDs} identify images already sent to~\texttt{Jet} by their positions in the original input, and the list is initially empty (\texttt{[]}).
\texttt{\{at\_token\}} gives~\texttt{Jet}'s cumulative output-token count,~\texttt{\{cot\}} contains the block of reasoning that ends at \texttt{\{at\_token\}} (up to $\Delta$ tokens), and~\texttt{\{delivered\}} lists new images' original IDs when~\texttt{Jet} receives them.
\texttt{\#~Criterion} introduces the statement. In $\boldsymbol{b}_i$, \texttt{\{i\}} is the original ID of $\boldsymbol{I}_i$. \texttt{\#~Options} labels the different options A (true) and B (false).

\begin{table*}[tp]
    \centering
    \caption{\texttt{Pilot} decision prompts. With thinking disabled, we score each statement from the first-token A/B logits (Eq.~\eqref{eq:pilot_score}). For spatial reasoning benchmarks, statement $\boldsymbol{b}_i$ uses~\texttt{spatial reasoning} instead of~\texttt{visual reasoning}.}
    \label{tab:supp_decision_prompts}
    \footnotesize
    \setlength{\tabcolsep}{5pt}
    \renewcommand{\arraystretch}{1.0}
    \begin{tabular}{@{}>{\raggedright\arraybackslash}p{0.16\textwidth}>{\ttfamily\raggedright\arraybackslash}p{0.80\textwidth}@{}}
        \toprule
        Prompt structure & \normalfont Prompt detail \\
        \midrule
        System instruction & You are a System One decision model. You read the State and answer each Question by choosing exactly one of the listed options. You never explain. You answer with the single option label only. \\
        \addlinespace[5pt]
        Shared evidence & \# Evidence\newline
[Original question, candidate images, and accumulated state]\par\smallskip
Delivered original image IDs: []\par\smallskip
Partial reasoning through completion token \{at\_token\}:\newline
\{cot\}\par\smallskip
Delivered original image IDs at completion token \{at\_token\}: \{delivered\} \\
        \addlinespace[5pt]
        Reasoning Gate\newline statement $\boldsymbol{b}_{\text{reason}}$ & \# Criterion\newline
Additional step-by-step reasoning is needed before a sufficiently supported final answer to the original question can be produced.\par\smallskip
\# Options\newline
A. yes: Start or continue reasoning before producing the final answer.\newline
B. no: Produce the final answer now using the available evidence and reasoning.\par\smallskip
Respond with only the letter of the best option. \\
        \addlinespace[5pt]
        Evidence Selector\newline statement $\boldsymbol{b}_i$ & \# Criterion\newline
Original image \{i\} satisfies the image-delivery criterion.\newline
Image-delivery criterion:\newline
Given the question, current partial reasoning, and delivered images,\newline
this image should be provided now to help resolve the remaining\newline
visual reasoning.\par\smallskip
\# Options\newline
A. yes: The statement is true.\newline
B. no: The statement is false.\par\smallskip
Respond with only the letter of the best option. \\
        \bottomrule
    \end{tabular}
\end{table*}

\subsection{Jet generation prompts}
\label{app:jet_protocol}

Guided by~\texttt{Pilot},~\texttt{Jet} reasons or answers.
Table~\ref{tab:supp_jet_prompts} gives~\texttt{Jet}'s prompt details.
To start CoT, following the native CoT~\cite{qwen3.5,qwen38,team2026gemma},~\texttt{Jet} uses the~\emph{Original benchmark prompt} $\boldsymbol{q}$ with the initial images $\mathcal{I}_1^{\text{new}}$ that~\texttt{Pilot} selects in the first loop (Section~\ref{sec_jet}).
For multi-image questions, the~\emph{First-loop ID instruction} asks~\texttt{Jet} to use the original position printed in each~\emph{Image label}.
During inference, when~\texttt{Pilot} skips CoT in the first loop, the~\emph{Direct-answer instruction} requests the final answer in the task's format. 
If no format is specified, we further add the~\emph{Direct-answer suffix}.
To continue reasoning about $\boldsymbol{q}$,~\texttt{Jet} uses $\mathcal{H}_k$, which records the CoT tokens it generated and the images it received in earlier loops.
We add the~\emph{Continuation instruction} only if~\texttt{Pilot} chooses to continue CoT and delivers new images, prompting~\texttt{Jet} to reassess its earlier conclusions using those images.
When~\texttt{Pilot} decides to stop CoT, the~\emph{Final-answer instruction} asks~\texttt{Jet} to answer the original question without further reasoning.
Notably, for SPBench~\cite{li2026spatialladder}, we omit image IDs from~\texttt{Jet}'s prompts because multi-view images in SPBench are unordered.
And if~\texttt{Pilot} skips CoT in the first loop, we append only the~\emph{Direct-answer instruction} to the original prompt.

\begin{table*}[tp]
    \centering
    \captionsetup{singlelinecheck=false}
    \caption{\texttt{Jet} generation prompts.~\texttt{Monospaced text} gives the image labels and instructions added by~\textbf{JeVLM}.}
    \label{tab:supp_jet_prompts}
    \footnotesize
    \setlength{\tabcolsep}{5pt}
    \renewcommand{\arraystretch}{1.0}
    \begin{tabular}{@{}>{\raggedright\arraybackslash}p{0.16\textwidth}>{\ttfamily\raggedright\arraybackslash}p{0.80\textwidth}@{}}
        \toprule
        Prompt structure & \normalfont Prompt detail \\
        \midrule
        Task context & \normalfont \emph{Original benchmark prompt}\enspace$\boldsymbol{q}$\par\smallskip
\emph{Images and history}\enspace$\mathcal{I}_k^{\text{new}},\,\mathcal{H}_k$ \\
        \addlinespace[5pt]
        Image IDs & \textnormal{\emph{Image label}}\enspace Original image ID \{i\}:\par\smallskip
\textnormal{\emph{First-loop ID instruction}}\enspace Image IDs refer to the original candidate pool and remain unchanged throughout this conversation. When referring to an image, use its original ID rather than its position in the delivered images. \\
        \addlinespace[5pt]
        Reasoning/answering instruction & \textnormal{\emph{Direct-answer instruction}}\enspace Answer the original question now. Output only the final answer in the format required by the question. Do not include explanations, step-by-step reasoning, self-checks, or repeated answers.\par\smallskip
\textnormal{\emph{Direct-answer suffix}}\enspace Your final answer must contain only the letter of the correct option.\par\smallskip
\textnormal{\emph{Continuation instruction}}\enspace These are additional images for the same original question.\newline
Continue from your existing reasoning and incorporate the new visual evidence.\newline
Avoid repeating the question, listing all options again, or redoing analysis already established.\newline
Revisit earlier conclusions when the new evidence requires it.\newline
Image IDs refer to the original candidate pool, not the order of delivery.\newline
When ready, give the final answer in the format required by the original question.\par\smallskip
\textnormal{\emph{Final-answer instruction}}\enspace Produce the final answer to the original question now. Follow its original answer format. Do not add further step-by-step reasoning. \\
        \bottomrule
    \end{tabular}
\end{table*}

\section{Evaluation protocol}
\label{app:experimental_setup}

\subsection{Benchmark preparation and scoring}
\label{app:benchmark_data}
\label{app:benchmark_protocols}
\label{app:benchmark_splits}
\label{app:benchmark_inputs}
\label{app:benchmark_scoring}

\noindent\textbf{Question sampling.}
To balance the number of questions across benchmarks and reduce evaluation cost, we use a fixed set of 400 questions per benchmark for all comparisons in Section~\ref{sec:experiments}.
We sample without replacement using fixed random seeds, either uniformly from the evaluation split or uniformly within groups, with each group contributing questions roughly in proportion to its size.
Specifically, we sample uniformly from the publicly labeled subset of EgoSchema~\cite{mangalam2023egoschema}, MindCube TinyBench~\cite{wang2026mindcube}, and the pooled validation set of BLINK~\cite{fu2024blink}.
For proportional sampling, we group MVBench~\cite{li2024mvbench} by task and the NExT-QA~\cite{xiao2021next} multiple-choice test set by question type.
On SPBench~\cite{li2026spatialladder}, VSI-Bench-U~\cite{yang2025thinking}, and VSTI-Bench~\cite{fan2026vlm}, we also include at least one question per group.
We group all three by question type, further splitting SPBench by subset (single-image or multi-view) and answer format, and VSI-Bench-U by source dataset.
For Video-MME-v2~\cite{fu2026video}, we apply the same rule to videos grouped by their question-set annotations and keep all four questions from each of the 100 sampled videos.
Finally, ERQA~\cite{team2025gemini} contains exactly 400 questions, so we evaluate it in full.

\noindent\textbf{Frame sampling.}
For video reasoning benchmarks, we follow the official frame samplers and select a fixed number of frames uniformly over each clip.
The MVBench~\cite{li2024mvbench} sampler selects one frame near the midpoint of each equal-length segment.
We apply this rule with 16 segments on MVBench and NExT-QA~\cite{xiao2021next} and 32 on EgoSchema~\cite{mangalam2023egoschema}.
When an MVBench example includes start and end times, we sample frames within that interval.
For VSI-Bench-U~\cite{yang2025thinking} and VSTI-Bench~\cite{fan2026vlm}, we sample 32 evenly spaced frames, including the first and last frames of the clip.
Finally, we use the 64-frame setting of the Video-MME-v2~\cite{fu2026video} sampler, which divides the clip into 65 equal intervals and selects a frame at each internal boundary.

\noindent\textbf{Input resolution.}
On SPBench~\cite{li2026spatialladder}, MindCube~\cite{wang2026mindcube}, BLINK~\cite{fu2024blink}, and ERQA~\cite{team2025gemini}, we use the images supplied with each question at their original resolution.
We also keep the original resolution when extracting video frames on MVBench~\cite{li2024mvbench}, NExT-QA~\cite{xiao2021next}, and EgoSchema~\cite{mangalam2023egoschema}.
On VSI-Bench-U~\cite{yang2025thinking}, VSTI-Bench~\cite{fan2026vlm}, and Video-MME-v2~\cite{fu2026video}, we downscale frames with more than $262{,}144$ pixels while preserving their aspect ratio.
At inference, each backbone receives images in the order provided with each question and RGB video frames in chronological order. It then resizes the inputs proportionally and aligns their dimensions to its patch grid.
Both Qwen backbones~\cite{qwen3.5,qwen38} use the same limits on total pixel count. For square inputs, the minimum resolution is $64\times64$ pixels, and the maximum is $512\times512$ for a video frame or $1{,}024\times1{,}024$ for an image.
Gemma4-12B~\cite{team2026gemma} uses up to 280 visual tokens per image or video frame and resizes square inputs to $768\times768$.

\noindent\textbf{Scoring.}
We use the official scoring rules for most of the benchmarks, with scores on 0-100 and give 0 to invalid or missing answers.
On MVBench~\cite{li2024mvbench}, NExT-QA~\cite{xiao2021next}, EgoSchema~\cite{mangalam2023egoschema}, MindCube~\cite{wang2026mindcube}, and ERQA~\cite{team2025gemini}, we report the percentage of questions answered correctly.
For VSI-Bench-U~\cite{yang2025thinking}, VSTI-Bench~\cite{fan2026vlm}, and SPBench~\cite{li2026spatialladder}, we use accuracy for multiple-choice questions and mean relative accuracy~\cite{yang2025thinking} for numerical answers. 
We average scores within each question type and then across types.
On BLINK~\cite{fu2024blink}, we report the mean of the 14 task accuracies.
When we cannot directly match the response to an option, we use BLINK's answer-matching prompt with GPT-5.6-Terra to identify the model's choice.
The original BLINK used GPT-3.5-Turbo for this step.
For Video-MME-v2~\cite{fu2026video}, we score each question independently and report the percentage answered correctly across all 400 questions.

\begin{table}[t]
    \centering
    \caption{Inference settings for native CoT and~\textbf{JeVLM} across the three backbones. Both~\textbf{JeVLM} configurations share $\Delta$, $\theta_1$, and $\tau$. They differ only in the threshold for continuing CoT, $\theta_{2:K}$.}
    \label{tab:supp_settings}
    \small
    \setlength{\tabcolsep}{3pt}
    \begin{tabular*}{\columnwidth}{@{\extracolsep{\fill}}lr@{}}
        \toprule
        Setting & Value \\
        \midrule
        Temperature / top-$p$ / top-$k$ & $1.0$ / $0.95$ / $20$ \\
        Presence / repetition penalty & $0$ / $1$ \\
        Context limit & $262{,}144$ tokens \\
        Cumulative output budget $B$ & $131{,}072$ tokens \\
        Decision interval $\Delta$ & $1{,}024$ tokens \\
        Evidence Selector threshold $\tau$ & $0.1$ \\
        \midrule
        Configuration & $(\theta_1,\theta_{2:K})$ \\
        \textbf{JeVLM}$^\star$ & $(0.3,0.3)$ \\
        \textbf{JeVLM} & $(0.3,0.9)$ \\
        \bottomrule
    \end{tabular*}
\end{table}

\renewcommand{\dblfloatpagefraction}{0.5}
\begin{table*}[t]
    \centering
    \caption{Scores and latency on Qwen3.5-9B, Qwen3.8-27B, and Gemma4-12B. Cells give score ($\uparrow$) / mean latency ($\downarrow$, s per question) on 400 questions per benchmark. Overall averages all ten benchmarks, and the two Avg.\ columns average the six video and four image benchmarks separately. Shading marks ranks 1-3 for each metric within each backbone and column.}
    \label{tab:supp_score_latency}
    \definecolor{scorelatdark}{RGB}{199,195,255}
    \definecolor{scorelatmedium}{RGB}{220,218,255}
    \definecolor{scorelatlight}{RGB}{238,237,255}
    \setlength{\fboxsep}{0pt}
    \newcommand{\scorelatfirst}[1]{\colorbox{scorelatdark}{\strut#1}}
    \newcommand{\scorelatsecond}[1]{\colorbox{scorelatmedium}{\strut#1}}
    \newcommand{\scorelatthird}[1]{\colorbox{scorelatlight}{\strut#1}}
    \fontsize{6.2}{8.4}\selectfont
    \setlength{\tabcolsep}{0pt}
    \renewcommand{\arraystretch}{1.00}
    \begin{tabular*}{\textwidth}{@{\extracolsep{\fill}}l*{13}{c}@{}}
        \toprule
        & & \multicolumn{7}{c}{Video Reasoning} & \multicolumn{5}{c}{Image Reasoning} \\
        \cmidrule(lr){3-9}\cmidrule(l){10-14}
        Method & Overall & MV~\cite{li2024mvbench} & MME-v2~\cite{fu2026video} & NExT~\cite{xiao2021next} &
        Ego~\cite{mangalam2023egoschema} & VSI-U~\cite{yang2025thinking} & VSTI~\cite{fan2026vlm} & Avg. &
        SP~\cite{li2026spatialladder} & Mind~\cite{wang2026mindcube} & BLINK~\cite{fu2024blink} & ERQA~\cite{team2025gemini} & Avg. \\
        \midrule
        \multicolumn{14}{@{}l}{\textbf{Qwen3.5-9B~\cite{qwen3.5}}} \\
        Native CoT & 60.43/70.90 & 69.75/37.39 & 34.00/\scorelatthird{126.69} & 80.50/21.90 & 73.00/21.47 & 47.60/124.83 & \scorelatthird{61.68}/110.79 & 61.09/73.85 & 53.06/66.06 & 58.50/80.65 & \scorelatthird{70.19}/51.05 & \scorelatthird{56.00}/68.14 & \scorelatsecond{59.44}/66.48 \\
        ReViSe~\cite{xu2026towards} & -- & 21.50/81.34 & 4.75/192.95 & 31.75/52.66 & 27.25/60.68 & -- & -- & -- & -- & -- & -- & -- & -- \\
        VideoSeek~\cite{lin2026videoseek} & -- & 34.25/176.21 & 13.75/366.45 & 31.25/150.22 & 25.25/199.99 & 16.55/235.52 & 42.61/170.36 & 27.28/216.46 & -- & -- & -- & -- & -- \\
        DEER~\cite{yang2026dynamic} & 60.57/\scorelatsecond{52.70} & 69.00/\scorelatfirst{24.02} & \scorelatsecond{36.00}/133.97 & \scorelatfirst{84.50}/\scorelatfirst{13.81} & \scorelatsecond{74.00}/\scorelatfirst{12.91} & \scorelatsecond{49.43}/\scorelatfirst{83.32} & 59.81/\scorelatthird{75.06} & 62.12/\scorelatthird{57.18} & 52.57/\scorelatfirst{33.80} & \scorelatsecond{60.50}/\scorelatfirst{66.23} & 68.90/\scorelatsecond{37.31} & 51.00/\scorelatfirst{46.60} & 58.24/\scorelatfirst{45.99} \\
        VTS-V~\cite{bai2026multi} & 45.53/169.47 & 65.50/101.49 & 10.75/374.29 & 66.50/74.96 & 43.00/89.50 & 32.94/293.13 & 46.52/136.21 & 44.20/178.26 & 45.31/154.07 & 31.50/226.50 & 62.81/114.92 & 50.50/129.67 & 47.53/156.29 \\
        SOMA~\cite{qian2026soma} & 55.68/66.84 & 65.50/40.89 & 28.25/168.82 & \scorelatthird{81.75}/\scorelatsecond{14.51} & 71.50/24.24 & 39.89/\scorelatthird{87.78} & 54.89/102.18 & 56.96/73.07 & 51.84/\scorelatsecond{52.88} & 51.75/\scorelatthird{72.41} & 61.70/\scorelatthird{44.29} & 49.75/\scorelatsecond{60.37} & 53.76/\scorelatthird{57.49} \\
        TrimR~\cite{lin2026trimr} & \scorelatthird{61.14}/65.56 & \scorelatfirst{70.75}/34.60 & \scorelatthird{35.75}/149.94 & \scorelatsecond{83.25}/17.01 & \scorelatfirst{75.25}/\scorelatsecond{18.47} & \scorelatthird{48.43}/94.20 & 60.74/75.75 & \scorelatthird{62.36}/65.00 & \scorelatthird{53.14}/\scorelatthird{53.53} & \scorelatfirst{60.75}/76.74 & \scorelatfirst{70.85}/47.01 & 52.50/88.29 & \scorelatthird{59.31}/66.39 \\
        \textbf{JeVLM}$^\star$ & \scorelatfirst{61.97}/\scorelatthird{58.63} & \scorelatsecond{70.00}/\scorelatthird{34.37} & \scorelatfirst{36.25}/\scorelatsecond{106.10} & 80.75/17.17 & \scorelatthird{73.25}/23.13 & \scorelatfirst{49.57}/103.14 & \scorelatsecond{68.23}/\scorelatsecond{46.98} & \scorelatfirst{63.01}/\scorelatsecond{55.15} & \scorelatfirst{54.70}/60.41 & \scorelatthird{59.50}/78.74 & \scorelatsecond{70.40}/48.48 & \scorelatsecond{57.00}/67.76 & \scorelatfirst{60.40}/63.85 \\
        \textbf{JeVLM} & \scorelatsecond{61.37}/\scorelatfirst{49.87} & \scorelatsecond{70.00}/\scorelatsecond{32.90} & 35.50/\scorelatfirst{74.21} & 81.50/\scorelatthird{16.74} & \scorelatthird{73.25}/\scorelatthird{18.76} & 47.80/\scorelatsecond{85.62} & \scorelatfirst{68.61}/\scorelatfirst{43.72} & \scorelatsecond{62.78}/\scorelatfirst{45.33} & \scorelatsecond{53.94}/59.82 & 56.25/\scorelatsecond{66.81} & 69.39/\scorelatfirst{36.87} & \scorelatfirst{57.50}/\scorelatthird{63.26} & 59.27/\scorelatsecond{56.69} \\
        \midrule
        \multicolumn{14}{@{}l}{\textbf{Qwen3.8-27B~\cite{qwen38}}} \\
        Native CoT & \scorelatsecond{69.17}/74.27 & 76.50/\scorelatthird{44.64} & 44.00/105.37 & 84.00/16.48 & 78.00/30.16 & \scorelatthird{57.24}/120.64 & 70.59/93.82 & 68.39/68.52 & 55.95/82.86 & \scorelatsecond{77.00}/104.46 & \scorelatsecond{82.42}/63.88 & \scorelatsecond{66.00}/80.35 & \scorelatthird{70.34}/82.89 \\
        ReViSe~\cite{xu2026towards} & -- & 36.25/46.30 & 18.25/\scorelatfirst{71.65} & 28.75/18.36 & 31.50/\scorelatsecond{26.96} & -- & -- & -- & -- & -- & -- & -- & -- \\
        VideoSeek~\cite{lin2026videoseek} & -- & 62.00/162.02 & 31.50/480.92 & 68.75/103.00 & 59.50/161.03 & 43.10/328.72 & 60.76/136.38 & 54.27/228.68 & -- & -- & -- & -- & -- \\
        DEER~\cite{yang2026dynamic} & 69.07/64.46 & 76.75/\scorelatfirst{33.40} & 42.50/105.37 & \scorelatfirst{86.00}/\scorelatfirst{11.59} & \scorelatsecond{78.50}/\scorelatfirst{25.97} & 54.33/\scorelatsecond{95.24} & \scorelatfirst{72.48}/79.54 & 68.43/\scorelatthird{58.52} & \scorelatsecond{59.56}/77.41 & 74.50/85.48 & \scorelatthird{80.62}/57.67 & \scorelatthird{65.50}/72.92 & 70.05/73.37 \\
        VTS-V~\cite{bai2026multi} & 61.93/\scorelatthird{60.92} & 70.50/57.31 & 39.75/107.96 & 76.50/27.21 & 73.75/42.67 & 52.96/\scorelatfirst{91.73} & 63.73/\scorelatfirst{56.21} & 62.87/63.85 & 49.96/\scorelatsecond{55.55} & 65.50/92.81 & 68.92/\scorelatfirst{37.50} & 57.75/\scorelatfirst{40.21} & 60.53/\scorelatfirst{56.52} \\
        SOMA~\cite{qian2026soma} & 68.41/65.72 & 77.00/45.89 & \scorelatthird{44.50}/102.79 & 85.00/\scorelatsecond{12.61} & \scorelatfirst{80.00}/\scorelatthird{27.22} & 55.25/100.80 & 71.04/78.08 & \scorelatthird{68.80}/61.23 & \scorelatthird{57.75}/68.43 & 73.00/\scorelatsecond{82.65} & 77.09/58.34 & 63.50/80.38 & 67.84/72.45 \\
        TrimR~\cite{lin2026trimr} & 69.03/\scorelatsecond{60.74} & \scorelatthird{77.75}/\scorelatsecond{37.30} & 41.25/\scorelatsecond{82.06} & \scorelatsecond{85.50}/\scorelatthird{12.99} & 77.75/27.62 & 54.35/\scorelatthird{100.47} & \scorelatsecond{71.85}/\scorelatthird{76.91} & 68.08/\scorelatfirst{56.23} & \scorelatfirst{60.05}/\scorelatthird{68.29} & 76.25/\scorelatfirst{78.85} & 80.54/\scorelatthird{57.63} & 65.00/\scorelatthird{65.28} & \scorelatsecond{70.46}/\scorelatthird{67.51} \\
        \textbf{JeVLM}$^\star$ & \scorelatfirst{70.74}/76.65 & \scorelatfirst{80.00}/58.51 & \scorelatfirst{45.50}/103.32 & \scorelatthird{85.25}/17.02 & \scorelatthird{78.25}/35.19 & \scorelatfirst{60.68}/127.66 & \scorelatthird{71.48}/85.99 & \scorelatfirst{70.19}/71.28 & 57.48/85.08 & \scorelatfirst{79.75}/103.75 & \scorelatfirst{82.81}/63.22 & \scorelatfirst{66.25}/86.73 & \scorelatfirst{71.57}/84.69 \\
        \textbf{JeVLM} & \scorelatthird{69.14}/\scorelatfirst{58.69} & \scorelatsecond{79.00}/48.73 & \scorelatsecond{44.75}/\scorelatthird{83.83} & \scorelatthird{85.25}/13.76 & 77.75/29.66 & \scorelatsecond{59.68}/104.69 & 70.91/\scorelatsecond{61.26} & \scorelatsecond{69.56}/\scorelatsecond{56.99} & 54.96/\scorelatfirst{51.48} & \scorelatthird{76.50}/\scorelatthird{83.50} & 80.09/\scorelatsecond{49.51} & 62.50/\scorelatsecond{60.51} & 68.51/\scorelatsecond{61.25} \\
        \midrule
        \multicolumn{14}{@{}l}{\textbf{Gemma4-12B~\cite{team2026gemma}}} \\
        Native CoT & 49.41/371.12 & 52.25/487.03 & 26.75/1372.51 & 67.75/279.10 & 60.75/394.21 & 25.18/870.51 & 51.74/52.64 & 47.40/576.00 & 43.83/46.46 & 52.25/88.10 & 62.40/65.68 & \scorelatfirst{51.25}/54.95 & 52.43/63.80 \\
        ReViSe~\cite{xu2026towards} & -- & 1.00/\scorelatthird{64.61} & 0.25/\scorelatfirst{55.26} & 1.50/124.32 & 2.50/\scorelatsecond{78.58} & -- & -- & -- & -- & -- & -- & -- & -- \\
        VideoSeek~\cite{lin2026videoseek} & -- & 49.00/1619.63 & 28.75/3648.66 & 64.25/2520.86 & 53.75/2259.48 & 24.14/2331.31 & 47.01/2140.03 & 44.48/2420.00 & -- & -- & -- & -- & -- \\
        DEER~\cite{yang2026dynamic} & \scorelatthird{51.71}/283.02 & 56.00/364.31 & \scorelatfirst{32.00}/957.74 & \scorelatfirst{74.00}/253.66 & \scorelatfirst{64.25}/251.45 & \scorelatthird{26.00}/688.13 & 53.45/76.76 & \scorelatthird{50.95}/432.01 & 42.36/33.96 & \scorelatsecond{58.75}/\scorelatthird{61.88} & 65.08/73.89 & 45.25/68.40 & 52.86/59.53 \\
        VTS-V~\cite{bai2026multi} & 48.54/\scorelatthird{242.56} & \scorelatsecond{60.75}/112.36 & 14.00/631.85 & 72.50/\scorelatthird{58.60} & 50.75/116.14 & 20.98/\scorelatthird{201.09} & 50.46/93.95 & 44.91/\scorelatthird{202.33} & \scorelatsecond{46.92}/277.78 & 54.75/240.58 & \scorelatthird{65.30}/433.24 & 49.00/260.05 & \scorelatsecond{53.99}/302.91 \\
        SOMA~\cite{qian2026soma} & 50.64/333.28 & 51.75/544.59 & 27.50/1338.43 & 70.25/185.27 & \scorelatsecond{61.75}/301.25 & 25.94/693.98 & 57.25/55.95 & 49.07/519.91 & \scorelatfirst{47.25}/36.06 & \scorelatfirst{59.25}/70.18 & 64.45/\scorelatsecond{48.48} & 41.00/58.64 & 52.99/53.34 \\
        TrimR~\cite{lin2026trimr} & 50.03/361.24 & 53.75/537.66 & 26.25/1209.01 & 72.50/297.98 & 59.50/378.89 & 22.10/950.19 & \scorelatthird{57.29}/\scorelatthird{49.78} & 48.56/570.59 & 43.60/\scorelatthird{22.68} & \scorelatthird{57.50}/\scorelatsecond{61.32} & 64.60/\scorelatthird{55.56} & 43.25/\scorelatthird{49.31} & 52.24/\scorelatthird{47.22} \\
        \textbf{JeVLM}$^\star$ & \scorelatfirst{53.11}/\scorelatsecond{61.50} & \scorelatthird{60.50}/\scorelatfirst{30.06} & \scorelatsecond{30.50}/\scorelatthird{217.80} & \scorelatthird{73.00}/\scorelatsecond{30.50} & 61.25/\scorelatthird{84.46} & \scorelatfirst{29.88}/\scorelatfirst{47.00} & \scorelatfirst{59.24}/\scorelatsecond{19.01} & \scorelatfirst{52.39}/\scorelatsecond{71.47} & \scorelatthird{44.13}/\scorelatsecond{21.06} & 54.50/70.59 & \scorelatfirst{67.63}/58.39 & \scorelatsecond{50.50}/\scorelatsecond{36.10} & \scorelatfirst{54.19}/\scorelatsecond{46.54} \\
        \textbf{JeVLM} & \scorelatsecond{52.72}/\scorelatfirst{42.29} & \scorelatfirst{61.00}/\scorelatsecond{35.11} & \scorelatthird{30.00}/\scorelatsecond{105.37} & \scorelatsecond{73.50}/\scorelatfirst{15.42} & \scorelatthird{61.50}/\scorelatfirst{66.12} & \scorelatsecond{28.39}/\scorelatsecond{62.03} & \scorelatsecond{59.12}/\scorelatfirst{15.69} & \scorelatsecond{52.25}/\scorelatfirst{49.96} & 43.52/\scorelatfirst{17.74} & 52.75/\scorelatfirst{43.30} & \scorelatsecond{67.42}/\scorelatfirst{35.76} & \scorelatthird{50.00}/\scorelatfirst{26.37} & \scorelatthird{53.42}/\scorelatfirst{30.79} \\
        \bottomrule
    \end{tabular*}
    \par\smallskip
    \begin{minipage}{\textwidth}
        \small
        {\setlength{\fboxsep}{1pt}\scorelatfirst{1st}\enspace\scorelatsecond{2nd}\enspace\scorelatthird{3rd}}\quad
        Dashes mark unavailable results or averages with incomplete coverage.
        For the baselines, latency includes tool calls and waits for auxiliary models. The mean includes runs with no valid answer.
    \end{minipage}
\end{table*}

\subsection{Native CoT and JeVLM settings}
\label{app:execution_settings}
\label{app:settings_qwen35}
\label{app:settings_qwen38}
\label{app:settings_gemma}

For each backbone, we evaluate native CoT,~\textbf{JeVLM}$^\star$, and~\textbf{JeVLM} on the same questions (Section~\ref{sec:original_vs_jevml}).
All three use the same weights and candidate images or video frames. We run them in vLLM~\cite{kwon2023efficient} on a single NVIDIA H100 80GB GPU with the sampling parameters, context limit, and output budget $B$ in Table~\ref{tab:supp_settings}.
Native CoT starts with all input images and follows the backbone's stopping rule. In both~\textbf{JeVLM} configurations,~\texttt{Pilot} selects images for~\texttt{Jet} and decides whether~\texttt{Jet} should reason or answer directly.
We enable thinking for native CoT and~\texttt{Jet}'s reasoning turns and disable it for~\texttt{Pilot}'s decisions and~\texttt{Jet}'s direct answers. The two configurations differ only in the threshold $\theta_{2:K}$ for continuing CoT, which is higher in~\textbf{JeVLM}.

We run the unquantized Qwen3.5-9B~\cite{qwen3.5} checkpoint in BF16 and control thinking through its single \texttt{enable\_thinking} switch.
For Qwen3.8-27B~\cite{qwen38}, we use the FP8 checkpoint with BF16 activations. We set the reasoning effort to \texttt{xhigh} in the initial system message for native CoT and~\texttt{Jet}'s reasoning turns. As new images arrive,~\texttt{Jet} keeps this message in context.
For Gemma4-12B~\cite{team2026gemma}, we use the unquantized, instruction-tuned checkpoint in BF16 with its native thinking option. If~\texttt{Jet}'s reasoning text has no closing marker, we add one before sending new images or instructions in the next message.

\subsection{Baseline implementation details}
\label{app:baseline_adaptation}

We keep each baseline's settings fixed across benchmarks.

\noindent\textbf{Video frame selection.}
We run ReViSe~\cite{xu2026towards} in its published plug-and-play setting to select from the frames sampled for each video question (Section~\ref{app:benchmark_data}).
For VideoSeek~\cite{lin2026videoseek}, we restrict the authors' \emph{overview}, \emph{skim}, and \emph{focus} tools to the same candidate frames.

\noindent\textbf{Reasoning control.}
DEER~\cite{yang2026dynamic} asks the backbone for a trial answer during CoT. We follow the official stopping rule and end CoT if the model's confidence in that answer exceeds the threshold.
On all three backbones, DEER's CoT and final answer share the output budget $B$, and we count trial-answer tokens separately.
SOMA~\cite{qian2026soma} calls Jev-1.13.0 through the Jev API~\cite{almeida2026jev} to decide when to intervene during CoT. We use the authors' overthinking configuration and apply their default controller settings. 

\noindent\textbf{Auxiliary verifiers.}
VTS-V~\cite{bai2026multi} and TrimR~\cite{lin2026trimr} each use a second H100 for verification.
For VTS-V, the released verifier and visual tools share this GPU. We use a verifier logit-score threshold of 600 and allow up to 10 steps.
For video questions, we number the sampled frames in chronological order so a tool call can refer to a specific frame. We add any images the tools return to the backbone's context.
As for TrimR, we reimplement it following its published paper, monitoring the CoT every 50 generated tokens.
To check whether successive reasoning segments reach the same answer, our BF16 Qwen2.5-7B-Instruct verifier reads only the question, any answer choices, and the last three sentences of each segment.

\section{Per-benchmark comparisons}
\label{app:additional_analyses}
\label{app:efficiency_results}
\label{app:advanced_comparisons}

Table~\ref{tab:supp_score_latency} adds per-benchmark latency to the Qwen3.8-27B~\cite{qwen38} results in Tables~\ref{tab:original_vs_jevlm} and~\ref{tab:advanced_methods} and extends the baseline comparison to Qwen3.5-9B~\cite{qwen3.5} and Gemma4-12B~\cite{team2026gemma}.
On all three backbones,~\textbf{JeVLM}$^\star$ achieves the highest overall score, and~\textbf{JeVLM} has the lowest mean latency.

\section{Progressive visual evidence selection}
\label{app:qualitative}

\begin{figure*}[p]
    \centering
    \includegraphics[width=\textwidth]{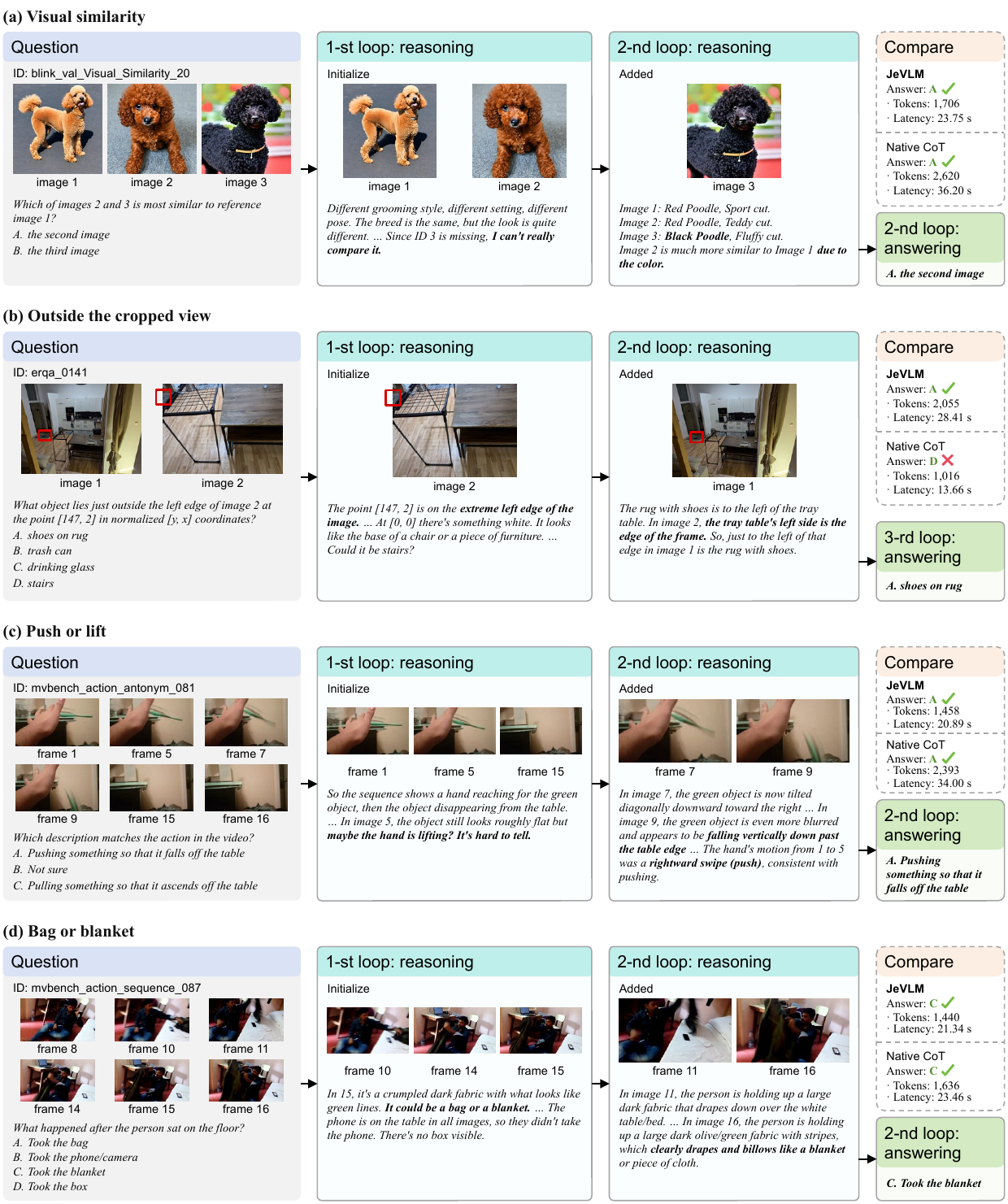}
    \caption{Progressive visual evidence selection on image and video reasoning questions.
    (a), (b) base on Gemma4-12B~\cite{team2026gemma} and (c), (d) base on Qwen3.8-27B~\cite{qwen38}.
    The red boxes in (b) mark the queried point in image~2 and corresponding area in image~1. The video inputs in (c) and (d) contain 16 sampled frames, and we just illustrate part of them.
    }
    \label{fig:supp_progressive_cases}
\end{figure*}

Figure~\ref{fig:supp_progressive_cases} extends the example in Figure~\ref{fig:pilot_progressive_evidence} to more cases. In (a), (c), and (d),~\texttt{Jet} reasons over the new evidence and answers on its own in the 2nd loop. In (b),~\texttt{Jet} continues reasoning until~\texttt{Pilot}'s Reasoning Gate requests the final answer at the start of the 3rd loop.
In (a),~\texttt{Jet} initially sees only one of the two candidate poodles. When~\texttt{Pilot} adds the black poodle in image~3,~\texttt{Jet} chooses image~2 because its red color matches the reference.
In (b),~\texttt{Jet} considers stairs just outside the cropped view. It locates the same tray table in the wider view and identifies the shoes on the rug just beyond the crop's left edge. Native CoT wrongly selects the stairs.
In (c),~\texttt{Pilot} first supplies frames~1, 5, and 15. From these frames,~\texttt{Jet} is unsure whether the hand lifts the green object. Frames~7 and~9 then show the object tilting downward and falling off the table after the hand's swipe, indicating a push.
In (d),~\texttt{Jet} initially sees three frames (10, 14, and~15) and considers both a bag and a blanket. Seeing the fabric drape over the table in frame~11 and billow in frame~16, it concludes that the person picked up the blanket.

\ifdefined\jevlmPrintSupplementReferences\jevlmPrintSupplementReferences\fi

\end{document}